%% file: iclr2027_conference.tex
\documentclass{article}
\usepackage[T1]{fontenc}
\usepackage{iclr2027_conference,times}

\usepackage{amsmath,amssymb,mathtools}
\usepackage{booktabs}
\usepackage{graphicx}
\usepackage{xcolor}
\usepackage{microtype}
\usepackage{tikz}
\usepackage{url}
\usepackage{float}
\usepackage{placeins}
\usepackage{colortbl}
\usepackage{wrapfig}
\usepackage{amsthm}
\usepackage{pifont}
\usepackage[most]{tcolorbox}
\usepackage{fvextra}
\definecolor{QualBug}{RGB}{248,215,215}
\definecolor{QualAdd}{RGB}{212,237,218}
\definecolor{QualRef}{RGB}{234,234,234}
\definecolor{QualAlt}{RGB}{252,232,190}
\newcommand{\qualfont}{\fontsize{5.3}{5.9}\selectfont}
\newcommand{\qualpass}{\textcolor{VEDPassGreen}{\ding{51}}}
\newcommand{\qualfail}{\textcolor{VEDFailRed}{\ding{55}}}
\newcommand{\qualhead}[2]{{\setlength{\fboxsep}{1.6pt}\noindent\colorbox{black!9}{\makebox[\dimexpr\linewidth-2\fboxsep\relax][l]{\scriptsize\textbf{#1}\hfill{\tiny\color{black!70}#2}}}}\par\nointerlineskip\vspace{-4.2pt}}
\newcommand{\qualcase}[3]{\par\noindent\makebox[\linewidth][l]{\footnotesize\textbf{#1}\hfill{\scriptsize\color{black!60}#2\hspace{0.5em}$\cdot$\hspace{0.5em}#3}}\par\vspace{1.5pt}}
\newcommand{\qualbackbone}[1]{\par\noindent\makebox[\linewidth][l]{\small\textbf{#1}\hspace{0.6em}\textcolor{black!35}{\leaders\hrule height 2.7pt depth -2.3pt\hfill}}\par\vspace{2pt}}
\newcommand{\qualswatch}[2]{{\setlength{\fboxsep}{0pt}\colorbox{#1}{\rule{0pt}{4.5pt}\hspace{7pt}}}\hspace{2.5pt}{\scriptsize #2}}
\newcommand{\quallegend}[1]{\par\noindent\makebox[\linewidth][r]{#1}\par\vspace{1pt}}
\definecolor{CiteBlue}{RGB}{38,78,178}
\usepackage[colorlinks=true,citecolor=CiteBlue,linkcolor=black,urlcolor=black]{hyperref}

\newtcblisting{promptbox}[1]{
  enhanced,
  breakable,
  listing only,
  listing engine=listings,
  title={#1},
  colback=white,
  colframe=black!48,
  colbacktitle=black!48,
  coltitle=white,
  fonttitle=\bfseries,
  boxrule=0.8pt,
  arc=2pt,
  outer arc=2pt,
  left=8pt,
  right=8pt,
  top=6pt,
  bottom=6pt,
  toptitle=3pt,
  bottomtitle=3pt,
  before skip=5pt,
  after skip=8pt,
  listing options={
    basicstyle=\ttfamily\footnotesize,
    columns=fullflexible,
    keepspaces=true,
    breaklines=true,
    showstringspaces=false
  }
}

\definecolor{BestResult}{RGB}{236,226,244}
\definecolor{SecondResult}{RGB}{230,239,244}

\newcommand{\armyes}{\textcolor{VEDPassGreen}{\ding{51}}}
\newcommand{\armno}{\textcolor{VEDFailRed}{\ding{55}}}
\newcommand{\armstar}[1]{\tikz[baseline=-0.12ex,scale=0.014]\path[draw=#1,line width=0.62pt,fill=#1]
  (90:5)--(126:2)--(162:5)--(198:2)--(234:5)--(270:2)--
  (306:5)--(342:2)--(18:5)--(54:2)--cycle;}
\newcommand{\armopenstar}[1]{\tikz[baseline=-0.12ex,scale=0.014]\path[draw=#1,line width=0.62pt,fill=white]
  (90:5)--(126:2)--(162:5)--(198:2)--(234:5)--(270:2)--
  (306:5)--(342:2)--(18:5)--(54:2)--cycle;}
\newcommand{\armcirclepair}[1]{%
  \tikz[baseline=-0.38ex]\path[draw=#1,line width=0.62pt,fill=#1] (0pt,0pt) circle (1.95pt);%
  \,{\scriptsize/}\,%
  \tikz[baseline=-0.38ex]\path[draw=#1,line width=0.62pt,fill=white] (0pt,0pt) circle (1.95pt);}
\newcommand{\armstarpair}[1]{\armstar{#1}\,\raisebox{-0.34ex}{\scriptsize/}\,\armopenstar{#1}}

\newif\ifdraftnotes
\draftnotesfalse

\ifdraftnotes
  \newcommand{\tbd}[1]{\textcolor{red!70!black}{[TBD: #1]}}
\else
  \newcommand{\tbd}[1]{}
\fi

\usepackage{multirow}
\newcommand{\method}{\textsc{VEDI}}

\newcommand{\repairset}{\mathcal{R}^{+}}
\newcommand{\editcost}{C}
\newcommand{\applyedit}{E}
\newcommand{\validator}{\mathcal{V}}

\definecolor{PencilOchre}{RGB}{166,99,24}
\definecolor{PencilYellow}{RGB}{224,168,55}
\definecolor{PencilWood}{RGB}{218,177,125}
\definecolor{PencilGraphite}{RGB}{55,55,55}
\definecolor{PencilEraser}{RGB}{196,102,112}

\definecolor{VEDStateBlue}{RGB}{40,91,135}
\definecolor{VEDPassGreen}{RGB}{44,112,57}
\definecolor{VEDFailRed}{RGB}{166,55,48}
\definecolor{VEDMutedGray}{RGB}{95,95,95}
\definecolor{VEDRepairPurple}{RGB}{91,62,122}
\definecolor{RefSFTBlue}{RGB}{253,190,133}
\definecolor{RefProOrange}{RGB}{219,112,147}
\definecolor{RefEditTeal}{RGB}{166,54,3}
\definecolor{RepairLightPurple}{RGB}{180,154,214}
\definecolor{VEDIDarkPurple}{RGB}{109,76,145}
\colorlet{VEDIRow}{CiteBlue!8}

\title{Learning from Failures:\\Verified Edit Distillation for\\Diffusion Language Models}

\author{Sungho Bae \& Hyunwoo Park \\
Graduate School of Data Science\\
Seoul National University}

\iclrfinalcopy

\begin{document}
\raggedbottom

\maketitle

\begin{abstract}
  \input{sec/00_abstract}
\end{abstract}

\input{sec/01_introduction}
\input{sec/02_preliminaries}
\input{sec/03_method}
\input{sec/04_experiments}
\input{sec/05_results}
\input{sec/06_analysis}
\input{sec/07_conclusion}

\input{sec/08_reproducibility}
\input{sec/09_ai_use}

\bibliography{references}
\bibliographystyle{iclr2027_conference}

\clearpage
\appendix
\raggedbottom
\makeatletter
\setlength{\@fptop}{0pt}
\makeatother
\input{sec/c_implementation}
\input{sec/d_additional_results}
\input{sec/g_additional_experiments}
\input{sec/e_additional_analysis}
\input{sec/f_qualitative_examples}

\input{sec/e_prompts}

\end{document}

%% file: sec/00_abstract.tex
Post-training of diffusion language models usually trains the model to
reconstruct a complete correct response. Learning from a correction of the
model's own failed output is harder, because the correction usually differs
from the failure in length. Standard masked SFT supervises tokens at fixed
positions, so it must treat the correction as a whole new response and cannot
express which tokens to keep and which to change. We propose Verified Edit
Distillation (VEDI), a post-training method that uses execution-verified
teacher repairs of the model's own failed programs. VEDI aligns each failure
with its repair, accounting for insertions and deletions, and trains one
backbone to predict where to edit and to reconstruct only the edited region.
Inference uses the original sampler, with no teacher or repair stage. We
evaluate VEDI on four diffusion language models, two variable-length (FlexMDM~8B,
DreamOn~7B) and two fixed-length (Dream-Coder~7B, DiffuCoder~7B). On the
variable-length models, VEDI improves over Base on all five benchmarks, by up to 12.7
HumanEval+ points. Trained on the same failures and repairs, VEDI exceeds
full-rewrite SFT by 6.3 and 5.0 HumanEval+ points, respectively, and matches or
exceeds it on MBPP+. On the fixed-length models, VEDI is again the best
trained method on all five benchmarks. Controlled comparisons indicate that
the gain depends on a real student failure, an edit target written for that
failure, and edit-location supervision that reaches the shared backbone. Code is available at
\url{https://github.com/oy6uns/vedi}.
\looseness=-1

%% file: sec/01_introduction.tex
\section{Introduction}
\label{sec:introduction}

Masked diffusion language models generate by repeatedly reconstructing
masked tokens, allowing positions to be resolved in a non-causal order
\citep{austin2021structured,sahoo2024mdlm}. Recent variable-length variants,
FlexMDM and DreamOn, also change the sequence length during generation, by
inserting tokens or by expanding and deleting masked positions
\citep{kim2025flexmdm,wu2026dreamon}. This removes a known failure mode of
fixed-length decoding, whose accuracy collapses when the length budget is
mis-set \citep{kim2026rainbow}, and lets the model decide its own length,
which matches or improves the best fixed-length setting on reasoning and
code \citep{li2025daedal,kim2025flexmdm}. Post-training for these models,
however, still scores or reconstructs a complete response, as in supervised
fine-tuning and reinforcement learning. The new ability to express an edit
to a completed program as keeping, remasking, deleting, and inserting tokens
has not yet been used as a source of supervision.

\begin{figure}[t]
  \centering
  \includegraphics[width=\linewidth]{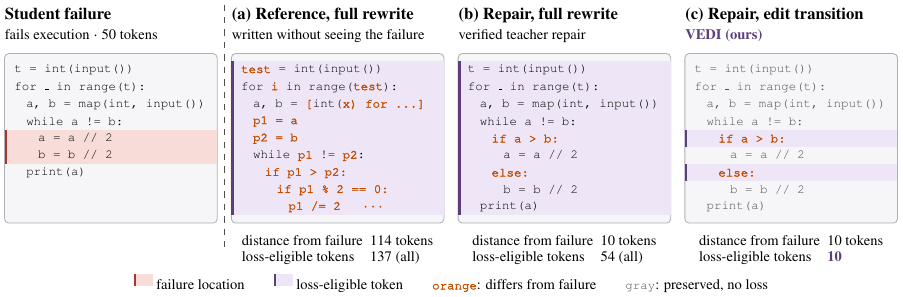}
  \vspace{-10pt}
  \caption{\textbf{Three ways to learn from the same failure.} (a) Aligning
  the failure to the reference rewrites 114 of 137 tokens. (b) The verified
  repair changes two lines, but full-rewrite training makes every token
  eligible for loss. (c) VEDI makes only the changed tokens eligible. Orange:
  differs from the failure; shaded: eligible for loss; gray: preserved.}
  \label{fig:teaser}
\end{figure}

What a failure can teach depends on which correct program it is compared
with. Masked training usually corrupts a reference answer and reconstructs
it. A reference, however, is written without seeing what the student
produced. When it differs from the student's own way of solving the
problem, the student is not refining what it already does but learning a
different solution from scratch. On our data, a reference requires 1.8 to
2.5 times as many edits as a repair written for the failure, and aligning
the failure to a reference instead of a repair costs more than 13
HumanEval+ points on both backbones (Section~\ref{sec:results_reference}). A
repair $r$ produced from the student's own failure $s$ stays close to it,
but it usually has a different length (97\% of the verified repairs in our
data change length), so the positions of $s$ and $r$ do not correspond and
a standard masked objective has no fixed set of positions at which to
supervise. Comparing the two position by position inflates the apparent
edit 4.3 times at the median; only an alignment that accounts for
insertions and deletions recovers which tokens to keep and which to change
(Appendix~\ref{app:alignment}). One choice then remains. Even with the
right target, training on the repair as a complete output does not
distinguish tokens that should be preserved from those that should be
changed. The useful supervision is the transition
$\Delta(s,r)$ from the failed program to a correct one.
Figure~\ref{fig:teaser} illustrates the three targets on one failure.

We introduce \textbf{Verified Edit Distillation (\method)}, which learns
this transition from model-generated failures. We sample completed rollouts
from a fixed student checkpoint $p_{\theta_0}$ and execute them. A rollout
that passes the execution validator $\validator$ becomes an identity target
that preserves the program; a failed rollout enters the repair procedure.
For each failure, a black-box teacher proposes $K$ candidate repairs given
the problem, the failure, and its execution feedback, and only candidates
that pass the same validator form the verified repair set $\repairset$.
Aligning the selected repair with the failure yields an edit transition
$\Delta=(a,\ell,v)$: a \textsc{Keep}/\textsc{Remask}/\textsc{Delete} label
$a$ for every token, an insertion count $\ell$ for every gap, and the
contents $v$ to fill in. Two losses share this transition. An EditSelector
predicts where to edit ($a$ and whether $\ell>0$), and a local
reconstruction loss rebuilds only the edited region with the backbone's own
denoising objective, conditioned on the preserved context. Both update a
single backbone $\theta$. The teacher supplies only text, so \method{}
needs neither teacher logits, a shared tokenizer, nor a shared generation
order. At inference the selector is discarded and the backbone runs with
its original sampler.

Our experiments separate three choices that prior work couples: whether
the failure is the student's own, whether the target is a reference or a
repair written for that failure, and whether the target is learned as a
whole response or as an aligned edit transition. Each choice helps, and the
last helps most. On DreamOn, learning the full repair with the failure in
context raises HumanEval+ by 7.7 points, and learning the same failure and
repair as an edit transition raises it by 12.7. Controlled comparisons then
show where the gain comes from: it shrinks when the failure is replaced by a
synthetically corrupted correct program, when the reconstruction region is
moved to a random position, and when the selector's gradient is blocked
from the backbone. The gain therefore depends on a real failure, on
reconstruction at the true edit site, and on an edit-location signal that
reaches the shared backbone.

Our main contributions are:
\begin{itemize}
  \item We formulate post-training for diffusion language
        models as learning execution-verified edit transitions from
        model-generated failures, and give a deterministic procedure that
        converts black-box text repairs into per-token edit labels, insertion
        counts, and reconstruction targets that exactly reconstruct the selected
        repair.
  \item We show that this supervision yields the largest average gain among
        the compared methods on two variable-length and two fixed-length
        backbones, using the same failures and repairs.
  \item We identify what the gain depends on through controlled comparisons:
        the student's own failure, an edit target written for it, and
        edit-location supervision that reaches the backbone.
\end{itemize}

%% file: sec/02_preliminaries.tex
\section{Background and Related Work}
\label{sec:background}

\subsection{Variable-Length Diffusion Language Models}
\label{sec:bg_vldlm}

Masked diffusion language models generate by iteratively predicting masked
tokens, so positions need not be resolved left to right
\citep{austin2021structured,sahoo2024mdlm}. LLaDA and Dream scale this
paradigm to general-purpose models (Dream by adapting a pretrained
autoregressive model), both aligned with supervised fine-tuning (SFT)
\citep{nie2025llada,ye2025dream}. These models generate on a fixed-length
canvas \citep{nie2025llada,wu2026dreamon}. FlexMDM learns, for each gap, the
expected number of tokens still to be inserted there and uses it as an
insertion rate, interleaving insertion with unmasking \citep{kim2025flexmdm};
DreamOn adds two length-control states, [expand] and [delete], that grow or
shrink the canvas \citep{wu2026dreamon}. Neither natively revises tokens it
has already decoded. Their length-changing operations nevertheless make it
possible to express a revision of a completed program as keeping, remasking,
deleting, and inserting tokens, which is the supervision we construct in
Section~\ref{sec:method}. To our knowledge, no post-training method yet
supervises such revisions directly.

\subsection{Edit Supervision and Auxiliary Objectives}
\label{sec:bg_edit_aux}

Post-training for diffusion models has mainly adapted objectives that score
a complete response: LLaDA~1.5 reduces the variance of preference
optimization, and d1 and DiffuCoder develop diffusion-specific reinforcement
learning \citep{zhu2025llada15,zhao2025d1,gong2025diffucoder}. Closer to our
work, ProSeCo trains a masked diffusion model to correct its own predicted
tokens \citep{schiff2026proseco}, and ME-DLM adds an edit stage with
replacement, deletion, and insertion targets on top of a fixed-length model
\citep{ren2026medlm}. Both spend inference steps on correction: ProSeCo
interleaves corrector passes with unmasking, and ME-DLM reserves part of a
fixed step budget for editing. Supervising edits or corrections predates
diffusion language models. The Levenshtein Transformer learns deletion and
insertion policies \citep{gu2019levenshtein}, LaserTagger and GECToR assign
each source token an edit tag, such as keep, delete, or one that adds tokens
\citep{malmi2019lasertagger,omelianchuk2020gector}, and LintSeq trains a code
model on edit sequences \citep{piterbarg2025lintseq}. In all of these
methods, diffusion-based or not, the predicted edits or corrections are
applied at inference.

VEDI uses edit operations only as training targets. A selector head predicts
them from the backbone hidden states and is discarded after training, so
generation keeps the original sampler. This follows auxiliary-task training,
in which an extra task on a shared representation can improve the main task
and its outputs are ignored at test time
\citep{caruana1997multitask,rei2017semisupervised}. Per-token discrimination
is also an effective pretraining signal for language encoders
\citep{clark2020electra}, and an added alignment loss on the hidden states of
diffusion transformers improves image generation \citep{yu2025repa}. What
differs in VEDI is the source of the edit targets, which we discuss next.

\subsection{Distilling Repairs from Model Failures}
\label{sec:bg_repairs}

Knowledge distillation trains a student on teacher outputs, either complete
sequences \citep{kim2016sequence} or teacher token distributions over
student-generated sequences \citep{agarwal2024gkd}. For code, execution
provides a verifier: synthetic programs can be filtered by tests before
training \citep{haluptzok2023teach,roziere2023codellama}, and execution
outcomes can train reward models or verifiers that select among candidates
\citep{le2022coderl,ni2023lever}. A second line conditions learning on the
model's own failed program. CYCLE, LETI, and RLEF feed the failure and its
execution feedback back to the model and train toward the reference
solution, the model's own program paired with its feedback, or a reward
\citep{ding2024cycle,wang2024leti,gehring2025rlef}; SCoRe does so from a
generic retry prompt without feedback \citep{kumar2025score}. These targets
are written without seeing the failure.
OpenCodeInterpreter instead distills GPT-4 revisions of GPT-3.5 drafts given
execution output \citep{zheng2024opencodeinterpreter}, but the drafts are not
the student's own. In all of these, the corrected program is learned as a
complete rewrite, which corresponds to our Repair SFT + Draft baseline
(Section~\ref{sec:results_main}). The edit methods of Section~\ref{sec:bg_edit_aux} avoid the rewrite, but their
targets are not repairs of the model's failures either: LintSeq synthesizes
edits from existing programs, and ProSeCo and ME-DLM derive their targets from
a ground-truth reference. Our Reference ProSeCo and Reference Edit controls
test the reference as a target (Section~\ref{sec:results_reference}). VEDI distills
execution-verified teacher repairs of the student's own failures and aligns
each pair into an edit transition, so supervision falls only on what must
change.

%% file: sec/03_method.tex
\section{Verified Edit Distillation}
\label{sec:method}

Verified Edit Distillation (\method{}) converts completed student rollouts
into edit-structured post-training supervision in three stages. We first
collect and execute rollouts from a fixed student checkpoint
(Section~\ref{sec:method_collection}). For failed rollouts, we then obtain
execution-validated teacher repairs, align each failure--repair pair, and
select one repair target (Section~\ref{sec:method_repair}). Finally, we train
the shared diffusion backbone with edit-location and local-reconstruction
objectives (Section~\ref{sec:method_training}).

\subsection{Model-Generated Failure Collection}
\label{sec:method_collection}

\begin{figure}[H]
  \begin{minipage}[t]{0.40\linewidth}
    \vspace{0pt}
    \hyphenpenalty=10000
    \exhyphenpenalty=10000
    \emergencystretch=1em
    Figure~\ref{fig:oped-overview} summarizes how we collect failures and
    construct verified repairs.

    For problem \(x\), the student samples a completed response
    \mbox{\(s\sim p_{\theta_0}(\cdot\mid x)\)}.
    Each rollout exposes the model's own errors, partial solutions, and choice
    of response length. We execute the raw decoded response directly, without
    code extraction or syntax filtering. The execution result routes each
    rollout into one of two supervision paths.
    \textcolor{VEDPassGreen}{\textbf{A passing rollout}} receives an identity
    target: every token is labeled \textsc{Keep}, every gap gets an insertion
    count of zero, and no tokens need to be reconstructed.
    \textcolor{VEDFailRed}{\textbf{A failed rollout}} is sent to the repair procedure in
    Section~\ref{sec:method_repair}.
  \end{minipage}\hfill
  \begin{minipage}[t]{0.57\linewidth}
    \vspace{-6pt}
    \centering
    \includegraphics[width=\linewidth]{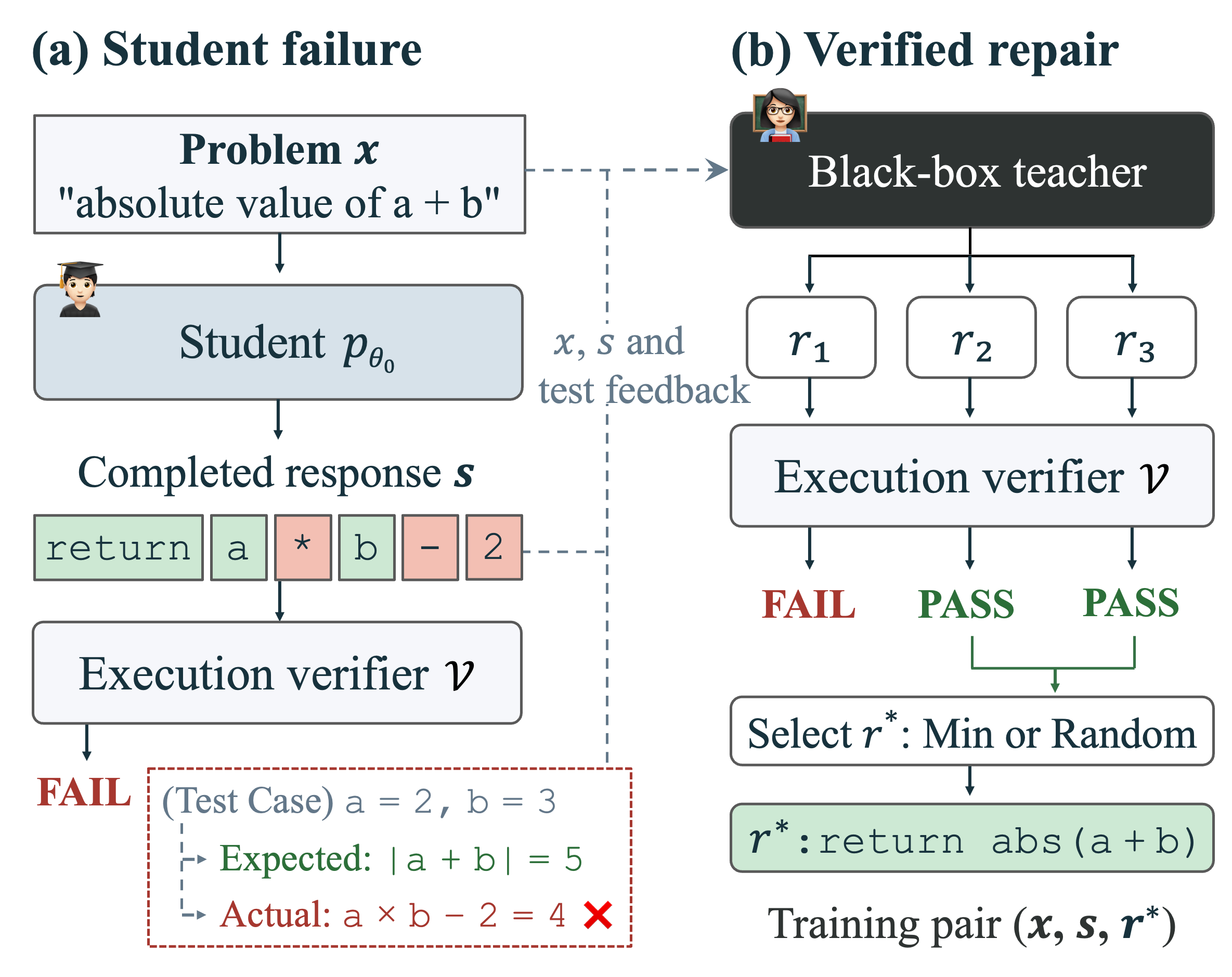}
    \vspace{-24pt}
    \caption{\textbf{Failure-conditioned repair construction.}}
    \label{fig:oped-overview}
  \end{minipage}
\end{figure}

\subsection{Execution-Validated Repair Selection and Alignment}
\label{sec:method_repair}

Let \(f(x,s)\) denote the failure feedback for response \(s\) (e.g.,
error messages and failing test cases). A black-box teacher conditioned on
\((x,s,f)\) produces \(K\) candidate programs
\(r_1,\ldots,r_K\). Each candidate is executed with the same pipeline used for
student rollouts, and only passing candidates are kept. Let
\(\validator(x,r)\in\{0,1\}\) indicate whether program \(r\) passes all tests
for \(x\). The verified repair set is
\[
  \repairset(x,s)
  =
  \{\,r_k:1\leq k\leq K,\ \validator(x,r_k)=1\,\}.
\]
If \(\repairset(x,s)=\varnothing\), the rollout provides no repair
target and is excluded from training.

For every \(r\in\repairset(x,s)\), we align \(s\) to \(r\) and derive
an edit transition \(\Delta(s,r)\) satisfying
\(\applyedit(s,\Delta(s,r))=r\). Our main experiments align tokens with an
exact longest common subsequence (LCS); an AST-based alignment is reported in
Appendix~\ref{app:ast_lcs}. The transition decomposes as
\(\Delta(s,r)=(a,\ell,v)\):
\(a_i\in\{\textsc{Keep},\textsc{Remask},\textsc{Delete}\}\) labels each
existing token \(i=1,\ldots,|s|\); \(\ell_j\in\mathbb{N}\) gives the number
of tokens inserted at each gap \(j=0,\ldots,|s|\); and \(v\) supplies the
contents of remasked and inserted positions.

VEDI-Min selects the verified repair whose transition has the lowest edit cost,
with a fixed total order \(\prec\) resolving ties:
\begin{equation}
  r^* = \min_{\prec}\operatorname*{arg\,min}_{r\in\repairset(x,s)}
  \editcost\bigl(\Delta(s,r)\bigr),
  \qquad
  \Delta^* = \Delta(s,r^*)=(a^*,\ell^*,v^*),
  \label{eq:vedi-min}
\end{equation}
where the edit cost
\(\editcost(\Delta)=\sum_{i=1}^{|s|}\mathbf{1}[a_i\neq\textsc{Keep}]
+\sum_{j=0}^{|s|}\ell_j\) counts remasked, deleted, and inserted tokens. This is a
deterministic projection only over the finite, teacher-discovered verified set;
it neither claims global minimality nor assumes that the closest repair is best
for generalization. VEDI-Random, which samples uniformly from the verified set,
tests whether
this selection rule explains the empirical gain. By construction, the selected
transition exactly recovers the selected repair,
\(\applyedit(s,\Delta^*)=r^*\), so the derived targets reproduce an
execution-valid program.

\subsection{Edit-Supervised Student Update}
\label{sec:method_training}

\begin{figure}[H]
  \centering
  \includegraphics[width=\linewidth]{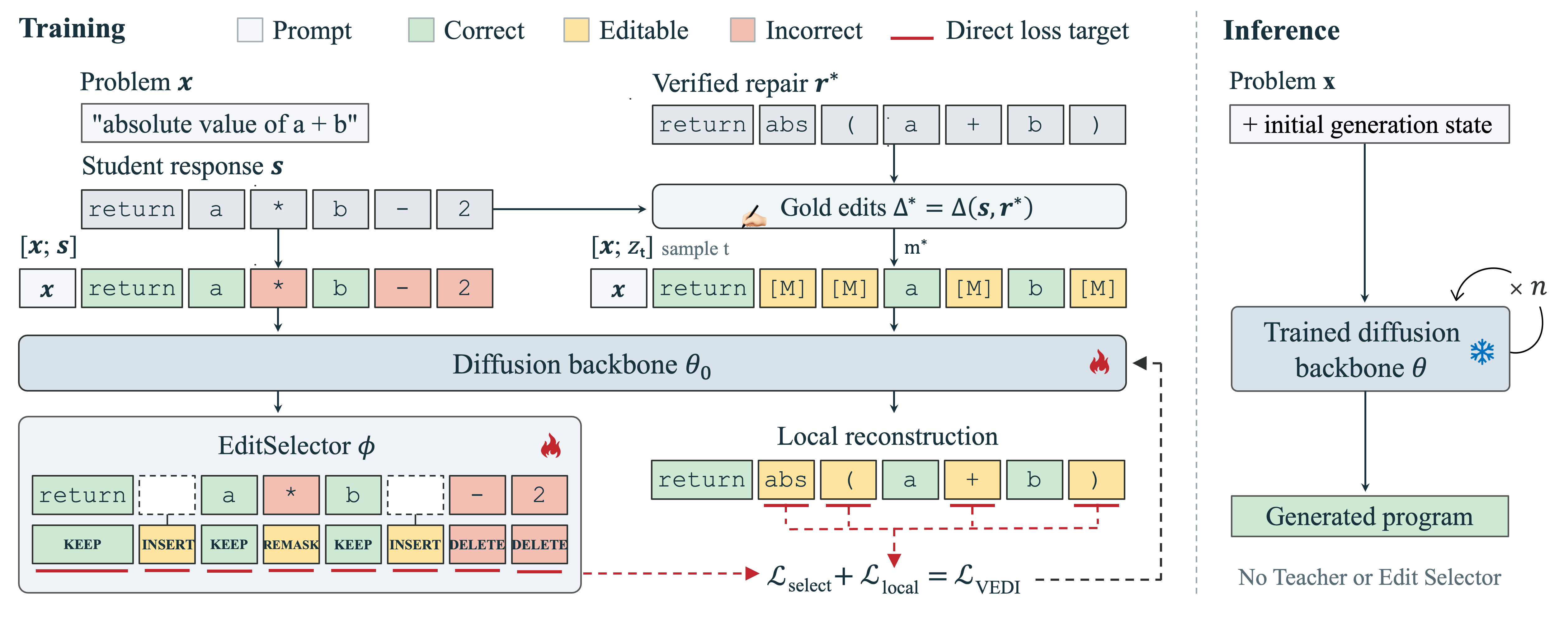}
  \vspace{-20pt}
  \caption{\textbf{VEDI training and inference.} Edit-location and local-reconstruction losses update one diffusion backbone; inference uses its original sampler.}
  \label{fig:training}
\end{figure}

Figure~\ref{fig:training} summarizes how the derived targets supervise the
shared diffusion backbone and how the trained model returns to its original
generation interface at inference time.

\paragraph{A factorized edit-transition objective.}
Let \(m^*=(a^*,\mathbf{1}[\ell^*>0])\) collect the selector targets: the
\textsc{Keep}/\textsc{Remask}/\textsc{Delete} label of every token in \(s\) and
the insert/no-insert decision of every gap. Given \(s\), the selected transition
\(\Delta^*=(a^*,\ell^*,v^*)\) is determined by \(m^*\) together with the
insertion counts \(\ell^*\) and the contents \(v^*\). Equivalently, given
\(s\), the pair \((m^*,r^*)\) specifies the selected transition and admits the
chain-rule factorization
\begin{equation}
  p_{\theta,\phi}(m^*,r^*\mid x,s)
  = \underbrace{p_{\theta,\phi}(m^*\mid x,s)}_{\text{where to edit}}
    \;
    \underbrace{p_\theta(r^*\mid x,s,m^*)}_{\text{how to fill}},
  \label{eq:factorization}
\end{equation}
which motivates one edit-selection term and one conditional reconstruction
term. The second factor uses only preserved
context: once \(m^*\) is fixed, the \textsc{Keep} tokens of \(s\) are given,
and remasked or deleted tokens are not shown to the reconstruction pass.

\paragraph{Edit selection.}
We instantiate the first factor with an \emph{EditSelector}, a light head with
parameters \(\phi\) on the final backbone hidden states. It predicts a
three-way action for each token and a binary insertion decision for each gap.
Let \(\mathcal{S}\) denote the \(|s|\) token decisions and \(|s|+1\) gap
decisions of \(s\), and split it into edited decisions \(\mathcal{S}^+\)
(\textsc{Remask}, \textsc{Delete}, or insert) and preserved decisions
\(\mathcal{S}^-=\mathcal{S}\setminus\mathcal{S}^+\). The selector loss is
\begin{equation}
  \mathcal{L}_{\text{select}}(\theta,\phi)
  = \sum_{i=1}^{|s|} w_i
      \bigl[-\log p_{\theta,\phi}(a_i^*\mid x,s)\bigr]
  + \sum_{j=0}^{|s|} w_j
      \bigl[-\log p_{\theta,\phi}(\mathbf{1}[\ell_j^*>0]\mid x,s)\bigr],
  \label{eq:selector-loss}
\end{equation}
where each decision is weighted by \(1/|\mathcal{S}^+|\) if it is edited
(\textsc{Remask}, \textsc{Delete}, or insert) and by
\(1/|\mathcal{S}^-|\) otherwise. This group normalization keeps the abundant
\textsc{Keep} labels from drowning out the edit signal. Because the selector
reads the backbone hidden states, this loss updates both \(\phi\) and \(\theta\),
so edit-location supervision shapes the failed-state representation used for
reconstruction as well.

\paragraph{Local reconstruction.}
Both backbones train the second factor with their own denoising objective,
corrupting only the remasked and inserted positions of \(r^*\):
\begin{equation}
  \mathcal{L}_{\text{local}}(\theta)
  = \mathbb{E}_{t\sim\mathcal{U}[0,1]}\;
    \mathbb{E}_{z_t\sim q_t(\cdot\mid r^*,m^*)}
    \bigl[\mathcal{L}^{\text{bb}}_t(\theta;\,x,z_t,r^*)\bigr].
  \label{eq:local-loss}
\end{equation}
During training, the reconstruction region is derived from the target \(m^*\),
rather than from the EditSelector's predictions.
Here \(q_t\) leaves every \textsc{Keep} token unchanged, and
\(\mathcal{L}^{\text{bb}}_t\) is the backbone's original loss evaluated only
at corrupted positions. FlexMDM realizes local reconstruction with its native
insertion and unmasking losses, whereas DreamOn applies masked-token
reconstruction on a repair-length canvas.
Appendix~\ref{app:backbone_reconstruction} and
Figure~\ref{fig:backbone_reconstruction} give the backbone-specific objectives
and length-handling details.

\paragraph{Training objective and inference.}
The training objective is
\begin{equation}
  \mathcal{L}_{\text{VEDI}}(\theta,\phi)
  = \mathcal{L}_{\text{select}}(\theta,\phi)
  + \mathcal{L}_{\text{local}}(\theta),
  \label{eq:vedi-loss}
\end{equation}
a normalized training surrogate of Equation~\ref{eq:factorization} with unit
weights and no tunable coefficient. Accordingly, passing rollouts contribute
only the preserved-decision term of \(\mathcal{L}_{\text{select}}\).
At inference, \(\phi\) is discarded and the trained backbone \(\theta\) runs
with its original sampler.

%% file: sec/04_experiments.tex
\section{Experimental Setup}
\label{sec:experiments}

\subsection{Models and Data}
\label{sec:experimental_models}

We post-train the released FlexMDM (8B) and DreamOn (7B) code models
\citep{kim2025flexmdm,wu2026dreamon} on failures sampled from TACO training
problems \citep{li2023taco}. The teacher, Qwen2.5-Coder-32B
\citep{hui2024qwen25coder}, proposes $K=4$ candidate repairs per failure;
its prompt is in Appendix~\ref{app:prompt_templates}. Within a backbone, every
arm starts from the same released checkpoint and, unless noted, shares the failure collection,
verified-repair pool, training budget, and validation protocol.
Appendix~\ref{app:implementation} gives collection statistics and optimization
settings.

\subsection{Research Questions and Comparisons}
\label{sec:experimental_baselines}

Each comparison changes one source of supervision while holding the backbone
and training protocol fixed; \textsc{Base} is the released checkpoint.
All SFT arms use each backbone's native masked-diffusion objective over the
full response, with the prompt left unmasked; VEDI applies the same objective
only to the aligned edit region and adds the selector loss.
At inference, every arm receives only the problem and uses the backbone's
original sampler; failed programs and the selector are used only in training.
Section~\ref{sec:results} addresses the first two questions with the main
comparisons, and Section~\ref{sec:analysis} addresses the last two with matched
controls and diagnostics.

\textit{Do failure-specific repairs provide better supervision?}
\textsc{Reference SFT} trains on the reference answer,
\textsc{Reference ProSeCo} adapts Progressive Self-Correction
\citep{schiff2026proseco}: a second forward pass corrects a generated draft
toward the same reference target. \textsc{Reference Edit} aligns a student
failure with the reference answer.
\textsc{Teacher-Solution SFT} and \textsc{Teacher-Solution Edit} replace the
reference with a solution that the teacher writes from scratch, without seeing
the failure, and \textsc{RFT} \citep{yuan2023rft}
trains on the student's own passing programs
(Appendix~\ref{app:scratch}).

\textit{How should verified repairs be used for post-training?}
\textsc{Repair SFT} predicts the full repair, \textsc{Repair SFT + Draft} also
receives the failed program, and VEDI learns the aligned edit transition.
\textsc{VEDI-Min} selects the minimum-edit verified repair, and
\textsc{VEDI-Random} samples one uniformly.

\textit{Why does edit supervision help?}
\textsc{Synthetic Corruption} replaces the student failure with a corrupted
correct program; \textsc{Random-Region Reconstruction} keeps the failure but
moves the reconstruction region to a size-matched random position.

\textit{What does edit-structured supervision buy?}
We decompose each arm's pass@1 change into gained and lost tasks and measure
scaling with supervised repair tokens.

\subsection{Evaluation}
\label{sec:experimental_evaluation}

We report pass@1 on in-domain TACO \citep{li2023taco} and on out-of-domain
HumanEval(+) \citep{chen2021codex,liu2023evalplus} and MBPP(+)
\citep{austin2021program,liu2023evalplus}, as three-seed means for trained
methods. Because the two backbones use different samplers and generation
budgets, we compare methods within, not across, backbones.

%% file: sec/05_results.tex
\section{Results}
\label{sec:results}

\subsection{Do Failure-Specific Repairs Provide Better Supervision?}
\label{sec:results_reference}

\begin{figure}[H]
  \centering
  \begin{minipage}[c]{0.46\linewidth}
    \centering
    \small
    \setlength{\tabcolsep}{2.4pt}
    \renewcommand{\arraystretch}{1.14}
    \begin{tabular}{@{}lccc@{}}
      \toprule
      Method & \shortstack{Student\\draft} & \shortstack{Aligned\\edit target} & Marker \\
      \midrule
      \rowcolor{gray!14}\multicolumn{4}{l}{\textit{Reference targets}}\\
      Reference SFT & \armno & \armno & \armcirclepair{RefSFTBlue}\\
      Reference ProSeCo & \armyes & \armno & \armcirclepair{RefProOrange}\\
      Reference Edit & \armyes & \armyes & \armcirclepair{RefEditTeal}\\
      \midrule
      \rowcolor{gray!14}\multicolumn{4}{l}{\textit{Verified-repair targets}}\\
      Repair SFT & \armno & \armno & \armstarpair{RepairLightPurple}\\
      VEDI-Min & \armyes & \armyes & \armstarpair{VEDIDarkPurple}\\
      \bottomrule
    \end{tabular}
  \end{minipage}\hfill
  \begin{minipage}[c]{0.515\linewidth}
    \centering
    \includegraphics[width=\linewidth]{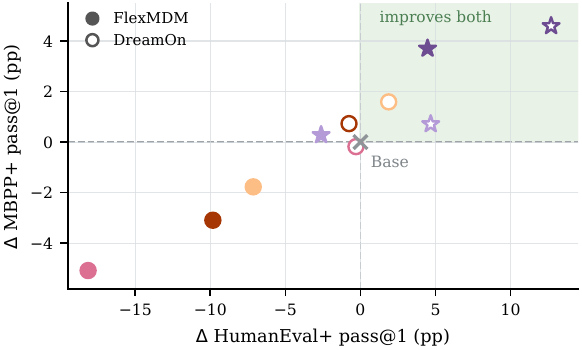}
  \end{minipage}
  \caption{\textbf{Reference targets versus verified repairs.} Left: the
  information available to each arm. \emph{Student draft}: a training forward
  pass is conditioned on a model-produced intermediate (a collected failure or
  a draft from an earlier pass). \emph{Aligned edit target}: the draft--target
  pair is converted into token/gap edit labels and edit-region reconstruction
  targets. Right: change in pass@1 relative to Base; the shaded quadrant
  improves both HumanEval+ and MBPP+. Circles denote reference-target controls
  and stars verified-repair arms; filled markers show FlexMDM and open markers
  DreamOn.}
  \label{fig:ref-vs-repair}
\end{figure}

Reference answers come for free, whereas verified repairs require sampling a
student failure, repairing it, and validating the result.
A repair differs from a reference in two ways: the teacher wrote it, and
the teacher wrote it for this failure. This section asks when each difference
matters (Figure~\ref{fig:ref-vs-repair}).

Under the same full-response SFT objective, Repair SFT exceeds Reference SFT
on HumanEval+ on both backbones (by 4.52 and 2.80 points), although MBPP+ is
mixed. To see where this difference comes from, Teacher-Solution SFT
trains on solutions that the same teacher writes from the problem alone,
without seeing the failure. Trained on the same failures, neither arm is
consistently better: Teacher-Solution SFT is higher on HumanEval+ and Repair
SFT is higher on TACO on both backbones (Appendix~\ref{app:scratch}). Under full rewriting, whether the target was
written for the failure therefore makes no consistent difference; the
advantage of Repair SFT over Reference SFT is explained by the teacher writing
the target.

With the student's draft as a training input, the result is different.
Both draft-conditioned reference controls fall short. Reference
ProSeCo stays near Base on DreamOn and degrades FlexMDM by 18.14 HumanEval+
points, and Reference Edit remains more than 13 HumanEval+ points below
VEDI-Min on both backbones. Replacing the reference with a teacher-written
solution does not change this: Teacher-Solution Edit remains 6.30 (DreamOn) and
7.35 (FlexMDM) HumanEval+ points below VEDI trained on the same failures
(Appendix~\ref{app:scratch}).

The shortfall is consistent with target distance: these three arms
pair a student draft with an endpoint written without seeing the
failure, rather than a repair written for it. For Reference Edit's pairs, a
reference answer requires 1.79 (DreamOn) and 2.52 (FlexMDM) times as many edits
as the verified repair at the median under the same alignment
(Appendix~\ref{app:target-size}). On FlexMDM, correcting toward such a distant
target also dominates ProSeCo's loss and leaves the insertion head undertrained.
A failure-specific repair therefore provides a more local target, concentrating
supervision on the changes needed to turn the observed failure into a passing
program.

In sum, a failure-specific repair matters as an edit target. Under full
rewriting, it performs similarly to a teacher solution written without seeing
the failure.
Section~\ref{sec:analysis_mechanisms}
separately tests the value of grounding supervision in the student's actual
failure.

\subsection{How Should Verified Repairs Be Used for Post-Training?}
\label{sec:results_main}

We read Table~\ref{tab:main_results} as a progression in how much of the
student's failure the supervision uses. Among its arms, only the two VEDI
variants improve over Base on all five suites on both backbones.

\input{sec/main_results_table}

\paragraph{Exposing the failure helps.}
Conditioning on the failed draft improves full-rewrite SFT on nine of ten
backbone--benchmark means, most clearly on DreamOn (+2.99 HumanEval+).
Supplying the same failure as an edit transition helps far more: VEDI-Min
exceeds Repair SFT on HumanEval+ by 7.09 points on FlexMDM and 8.02 on DreamOn.

\paragraph{Specifying what to change helps further.}
With the failure available in both arms, VEDI-Min still exceeds Repair SFT +
Draft on HumanEval+ by 6.34 and 5.03 points. The advantage is clearest on the
HumanEval family: on DreamOn, Repair SFT + Draft is higher on MBPP and
indistinguishable on MBPP+. Minimum-edit and random repair selection exchange
rank across benchmarks, and the rest of the paper uses minimum edit as the
default.
These results suggest that the gain comes from concentrating supervision on the
part of the failure that must change, rather than on the whole repair;
Section~\ref{sec:analysis_mechanisms} tests this with matched controls.

\paragraph{VEDI is also effective on fixed-length backbones.}
On two fixed-length models,
Dream-Coder \citep{xie2025dreamcoder} and DiffuCoder
\citep{gong2025diffucoder}, VEDI is again the highest trained arm on all five
suites (Appendix~\ref{app:fixed-length}). Aligning the failure with its repair
and supervising only what must change is thus also effective on fixed-length
models.

%% file: sec/main_results_table.tex
\begin{table}[t]
\centering
\caption{\textbf{Code generation on two variable-length diffusion backbones.} Pass@1 (\%) on five evaluation suites. Trained arms report the mean $\pm$ standard deviation over three seeds. Parentheses give changes from Base in percentage points.}
\label{tab:main_results}
\vspace{6pt}
\small\setlength{\tabcolsep}{2.5pt}\renewcommand{\arraystretch}{1.12}
\setlength{\arrayrulewidth}{0.3pt}
\begin{tabular}{@{}lr@{\hspace{3pt}}rrrr@{}}
\toprule
Method & TACO & HumanEval & HumanEval+ & MBPP & MBPP+\\
\midrule
\rowcolor{gray!14}\multicolumn{6}{l}{\textit{FlexMDM (8B)}}\\
Base & 1.93 & 50.00 & 46.57 & 64.00 & 54.35\\
Synthetic Corruption & 2.63{\tiny$\pm$0.26}\,{\scriptsize\textcolor{VEDPassGreen}{(+0.70)}} & 44.82{\tiny$\pm$0.97}\,{\scriptsize\textcolor{VEDFailRed}{(-5.18)}} & 41.35{\tiny$\pm$1.26}\,{\scriptsize\textcolor{VEDFailRed}{(-5.22)}} & 63.45{\tiny$\pm$2.42}\,{\scriptsize\textcolor{VEDFailRed}{(-0.55)}} & 53.90{\tiny$\pm$2.41}\,{\scriptsize\textcolor{VEDFailRed}{(-0.45)}}\\
Repair SFT & 2.94{\tiny$\pm$0.31}\,{\scriptsize\textcolor{VEDPassGreen}{(+1.01)}} & 47.76{\tiny$\pm$0.71}\,{\scriptsize\textcolor{VEDFailRed}{(-2.24)}} & 43.95{\tiny$\pm$1.00}\,{\scriptsize\textcolor{VEDFailRed}{(-2.62)}} & 64.40{\tiny$\pm$0.76}\,{\scriptsize\textcolor{VEDPassGreen}{(+0.40)}} & 54.63{\tiny$\pm$1.13}\,{\scriptsize\textcolor{VEDPassGreen}{(+0.28)}}\\
Repair SFT + Draft & 3.41{\tiny$\pm$0.42}\,{\scriptsize\textcolor{VEDPassGreen}{(+1.48)}} & 48.21{\tiny$\pm$2.55}\,{\scriptsize\textcolor{VEDFailRed}{(-1.79)}} & 44.70{\tiny$\pm$2.52}\,{\scriptsize\textcolor{VEDFailRed}{(-1.87)}} & 65.10{\tiny$\pm$1.63}\,{\scriptsize\textcolor{VEDPassGreen}{(+1.10)}} & 55.51{\tiny$\pm$1.46}\,{\scriptsize\textcolor{VEDPassGreen}{(+1.16)}}\\
\midrule
\rowcolor{VEDIRow}VEDI-Random & \textbf{3.70}{\tiny$\pm$0.68}\,{\scriptsize\textcolor{VEDPassGreen}{(+1.77)}} & 53.76{\tiny$\pm$1.11}\,{\scriptsize\textcolor{VEDPassGreen}{(+3.76)}} & 50.67{\tiny$\pm$0.89}\,{\scriptsize\textcolor{VEDPassGreen}{(+4.10)}} & \textbf{68.28}{\tiny$\pm$1.30}\,{\scriptsize\textcolor{VEDPassGreen}{(+4.28)}} & \textbf{58.69}{\tiny$\pm$1.36}\,{\scriptsize\textcolor{VEDPassGreen}{(+4.34)}}\\
\rowcolor{VEDIRow}VEDI-Min & 3.54{\tiny$\pm$0.28}\,{\scriptsize\textcolor{VEDPassGreen}{(+1.61)}} & \textbf{54.42}{\tiny$\pm$0.70}\,{\scriptsize\textcolor{VEDPassGreen}{(+4.42)}} & \textbf{51.04}{\tiny$\pm$0.65}\,{\scriptsize\textcolor{VEDPassGreen}{(+4.47)}} & 67.50{\tiny$\pm$0.94}\,{\scriptsize\textcolor{VEDPassGreen}{(+3.50)}} & 58.05{\tiny$\pm$0.77}\,{\scriptsize\textcolor{VEDPassGreen}{(+3.70)}}\\
\midrule
\rowcolor{gray!14}\multicolumn{6}{l}{\textit{DreamOn (7B)}}\\
Base & 3.11 & 52.44 & 48.17 & 70.37 & 58.99\\
Synthetic Corruption & 3.15{\tiny$\pm$0.68}\,{\scriptsize\textcolor{VEDPassGreen}{(+0.04)}} & 51.22{\tiny$\pm$1.83}\,{\scriptsize\textcolor{VEDFailRed}{(-1.22)}} & 47.92{\tiny$\pm$1.37}\,{\scriptsize\textcolor{VEDFailRed}{(-0.25)}} & 69.75{\tiny$\pm$1.07}\,{\scriptsize\textcolor{VEDFailRed}{(-0.62)}} & 59.88{\tiny$\pm$0.55}\,{\scriptsize\textcolor{VEDPassGreen}{(+0.89)}}\\
Repair SFT & 3.94{\tiny$\pm$0.14}\,{\scriptsize\textcolor{VEDPassGreen}{(+0.83)}} & 55.49{\tiny$\pm$1.06}\,{\scriptsize\textcolor{VEDPassGreen}{(+3.05)}} & 52.85{\tiny$\pm$1.54}\,{\scriptsize\textcolor{VEDPassGreen}{(+4.68)}} & 71.52{\tiny$\pm$0.66}\,{\scriptsize\textcolor{VEDPassGreen}{(+1.15)}} & 59.70{\tiny$\pm$0.55}\,{\scriptsize\textcolor{VEDPassGreen}{(+0.71)}}\\
Repair SFT + Draft & 3.90{\tiny$\pm$0.08}\,{\scriptsize\textcolor{VEDPassGreen}{(+0.79)}} & 59.55{\tiny$\pm$1.27}\,{\scriptsize\textcolor{VEDPassGreen}{(+7.11)}} & 55.84{\tiny$\pm$1.01}\,{\scriptsize\textcolor{VEDPassGreen}{(+7.67)}} & \textbf{75.57}{\tiny$\pm$0.93}\,{\scriptsize\textcolor{VEDPassGreen}{(+5.20)}} & 63.40{\tiny$\pm$0.55}\,{\scriptsize\textcolor{VEDPassGreen}{(+4.41)}}\\
\midrule
\rowcolor{VEDIRow}VEDI-Random & \textbf{4.73}{\tiny$\pm$0.25}\,{\scriptsize\textcolor{VEDPassGreen}{(+1.62)}} & 62.80{\tiny$\pm$0.61}\,{\scriptsize\textcolor{VEDPassGreen}{(+10.36)}} & 59.50{\tiny$\pm$0.61}\,{\scriptsize\textcolor{VEDPassGreen}{(+11.33)}} & 72.57{\tiny$\pm$2.02}\,{\scriptsize\textcolor{VEDPassGreen}{(+2.20)}} & 62.70{\tiny$\pm$0.92}\,{\scriptsize\textcolor{VEDPassGreen}{(+3.71)}}\\
\rowcolor{VEDIRow}VEDI-Min & 4.65{\tiny$\pm$0.40}\,{\scriptsize\textcolor{VEDPassGreen}{(+1.54)}} & \textbf{64.84}{\tiny$\pm$2.88}\,{\scriptsize\textcolor{VEDPassGreen}{(+12.40)}} & \textbf{60.87}{\tiny$\pm$1.11}\,{\scriptsize\textcolor{VEDPassGreen}{(+12.70)}} & 72.75{\tiny$\pm$0.70}\,{\scriptsize\textcolor{VEDPassGreen}{(+2.38)}} & \textbf{63.58}{\tiny$\pm$0.81}\,{\scriptsize\textcolor{VEDPassGreen}{(+4.59)}}\\
\bottomrule
\end{tabular}
\end{table}

%% file: sec/06_analysis.tex
\section{Analysis and Limitations}
\label{sec:analysis}

\subsection{Why Does Edit Supervision Help?}
\label{sec:analysis_mechanisms}

We test four parts of this explanation: the student's own failure,
reconstruction at the true edit site, correct edit labels for the selector,
and a selector that updates the shared backbone.

\begin{figure}[H]
  \centering
  \includegraphics[width=0.92\linewidth]{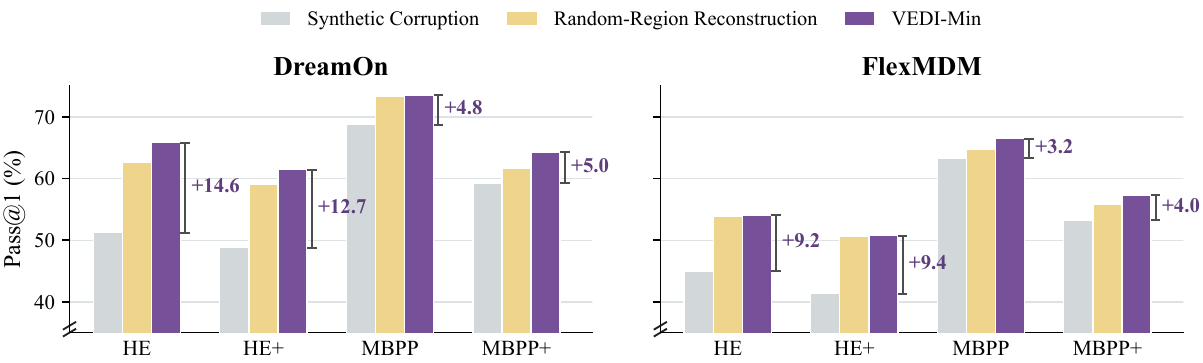}
  \vspace{-10pt}
  \caption{\textbf{Performance of failure-state and reconstruction-region controls.}
  Annotations report the improvement of VEDI-Min over Synthetic Corruption in
  percentage points.}
  \label{fig:failure_localization_controls}
\end{figure}
\vspace{-14pt}

\paragraph{A synthetic failure does not replace a real one.}
Synthetic Corruption keeps VEDI's selector, edit labels, and edit-region
reconstruction but derives them from a corrupted correct program instead of a
real student failure. It falls below Base on HumanEval+ on both backbones and
trails VEDI-Min by 9.37 points on FlexMDM and 12.65 on DreamOn. Random-Region
Reconstruction, which keeps the real failure, exceeds Synthetic Corruption by
9.30 and 10.37 HumanEval+ points on FlexMDM and DreamOn, respectively. The edit
format alone is therefore not what helps: the same machinery fails when the
failure is artificial.

\vspace{-6pt}
\paragraph{A random reconstruction region does not match VEDI.}
Random-Region Reconstruction keeps the real failure and its edit labels but
moves the reconstruction region to a size-matched random position. This is not
a fully controlled test: the random regions cover 69\% and 64\%
of the true edit tokens. Even so, reconstructing a random region never
exceeds VEDI.

\setlength{\intextsep}{5pt}
\begin{table}[H]
  \centering
  \caption{\textbf{Ablations of edit supervision.} Pass@1 (\%), three-seed
  mean $\pm$ std. Each row removes one component from VEDI-Min
  (Table~\ref{tab:main_results}); label rows drop the selector loss for that
  label.}
  \label{tab:ablation}
  \vspace{4pt}
  \footnotesize
  \setlength{\tabcolsep}{4pt}
  \renewcommand{\arraystretch}{1.08}
  \begin{tabular}{@{}llrrrrrr@{}}
    \toprule
    & & \multicolumn{3}{c}{FlexMDM} & \multicolumn{3}{c}{DreamOn} \\
    \cmidrule(lr){3-5}\cmidrule(l){6-8}
    Component & Setting & TACO & HE+ & MBPP+ & TACO & HE+ & MBPP+ \\
    \midrule
    \rowcolor{VEDIRow}Full method & VEDI-Min & \textbf{3.54}{\tiny$\pm$0.28} & \textbf{51.04}{\tiny$\pm$0.65} & \textbf{58.05}{\tiny$\pm$0.77} & \textbf{4.65}{\tiny$\pm$0.40} & \textbf{60.87}{\tiny$\pm$1.11} & \textbf{63.58}{\tiny$\pm$0.81} \\
    \midrule
    Alignment & w/o alignment & 2.14{\tiny$\pm$0.20} & 43.75{\tiny$\pm$1.51} & 53.15{\tiny$\pm$1.59} & 3.32{\tiny$\pm$0.14} & 52.44{\tiny$\pm$2.20} & 60.58{\tiny$\pm$0.95} \\
    \midrule
    \multirow{3}{*}{Edit labels} & w/o \textsc{Insert} & 2.54{\tiny$\pm$0.33} & 44.84{\tiny$\pm$3.32} & 54.10{\tiny$\pm$1.97} & 4.03{\tiny$\pm$0.31} & 57.93{\tiny$\pm$0.61} & 62.26{\tiny$\pm$1.46} \\
      & w/o \textsc{Delete} & 3.00{\tiny$\pm$0.53} & 48.29{\tiny$\pm$0.78} & 56.31{\tiny$\pm$0.43} & 4.19{\tiny$\pm$0.14} & 56.71{\tiny$\pm$0.61} & 61.90{\tiny$\pm$0.79} \\
      & w/o \textsc{Remask} & 3.30{\tiny$\pm$0.22} & 49.25{\tiny$\pm$1.41} & 57.96{\tiny$\pm$0.99} & 3.74{\tiny$\pm$0.22} & 55.08{\tiny$\pm$1.76} & 61.29{\tiny$\pm$0.67} \\
    \midrule
    Selector gradient & Detached VEDI & 3.17{\tiny$\pm$0.60} & 44.66{\tiny$\pm$3.45} & 53.44{\tiny$\pm$3.32} & 3.69{\tiny$\pm$0.64} & 56.81{\tiny$\pm$0.93} & 62.24{\tiny$\pm$0.26} \\
    \bottomrule
  \end{tabular}
\end{table}

\vspace{-6pt}
\paragraph{Alignment and every edit label contribute.}
Without alignment, labels compare failure and repair position by
position (Appendix~\ref{app:alignment}), and HumanEval+ drops by 7.29 (FlexMDM)
and 8.43 (DreamOn) points, to the level of Repair SFT. Dropping the selector
loss for one label lowers all three benchmarks
(Table~\ref{tab:ablation}), most for \textsc{Insert} on FlexMDM and
\textsc{Remask} on DreamOn.

\begin{table}[H]
  \centering
  \caption{\textbf{Edit localization with and without selector gradients.}
  (a) Selector predictions; AUPRC and AUROC are for non-\textsc{Keep} tokens.
  (b) AUPRC of a linear probe on frozen backbone states.}
  \label{tab:detach}
  \vspace{4pt}
  \footnotesize
  \renewcommand{\arraystretch}{1.0}
  \setlength{\tabcolsep}{0pt}
  \begin{tabular*}{0.9\linewidth}{@{\extracolsep{\fill}}lrrr>{\hspace{10pt}}rrr@{}}
    \toprule
    & \multicolumn{3}{c}{FlexMDM} & \multicolumn{3}{c}{DreamOn} \\
    \cmidrule{2-4}\cmidrule(l{10pt}){5-7}
    (a) Method & Edit F1 & AUPRC & AUROC & Edit F1 & AUPRC & AUROC \\
    \midrule
    VEDI & 0.736 & 0.783 & 0.917 & 0.578 & 0.621 & 0.820 \\
    Detached VEDI & 0.599\,{\tiny\textcolor{VEDFailRed}{(-0.138)}} & 0.661\,{\tiny\textcolor{VEDFailRed}{(-0.122)}} & 0.841\,{\tiny\textcolor{VEDFailRed}{(-0.076)}} & 0.464\,{\tiny\textcolor{VEDFailRed}{(-0.114)}} & 0.418\,{\tiny\textcolor{VEDFailRed}{(-0.204)}} & 0.706\,{\tiny\textcolor{VEDFailRed}{(-0.114)}} \\
    \bottomrule
  \end{tabular*}

  \vspace{3pt}
  {
  \begin{tabular*}{0.9\linewidth}{@{\extracolsep{\fill}}lrrrr>{\hspace{10pt}}rrrr@{}}
    \toprule
    & \multicolumn{4}{c}{FlexMDM} & \multicolumn{4}{c}{DreamOn} \\
    \cmidrule{2-5}\cmidrule(l{10pt}){6-9}
    (b) Method & Mean & \textsc{Remask} & \textsc{Delete} & \textsc{Insert} & Mean & \textsc{Remask} & \textsc{Delete} & \textsc{Insert} \\
    \midrule
    Base & 0.228 & 0.234 & 0.324 & 0.126 & 0.310 & 0.269 & 0.510 & 0.151 \\
    Repair SFT & 0.246 & 0.239 & 0.351 & 0.148 & 0.313 & 0.275 & 0.517 & 0.147 \\
    Detached VEDI & 0.248 & 0.246 & 0.346 & 0.153 & 0.314 & 0.277 & 0.517 & 0.149 \\
    VEDI & \textbf{0.318} & \textbf{0.331} & \textbf{0.407} & \textbf{0.216} & \textbf{0.408} & \textbf{0.350} & \textbf{0.628} & \textbf{0.246} \\
    \bottomrule
  \end{tabular*}}
\end{table}

\vspace{-6pt}
\paragraph{Selector supervision shapes the shared backbone.}
At inference, the selector is gone, so its benefit must pass through the shared
backbone. Detached VEDI uses the same targets but does not let the selector
update the backbone. The same failure--repair pairs still train it through
edit-region reconstruction. HumanEval+ then drops by 6.38 points on
FlexMDM and 4.06 on DreamOn (Table~\ref{tab:ablation}), and
the selector's edit localization also degrades
(Table~\ref{tab:detach}a).
We then freeze each checkpoint, feed
it a failed program, and train a linear probe on its hidden states to predict
the edit labels of failures from held-out problems
(Table~\ref{tab:detach}b). On both backbones, VEDI exceeds Detached VEDI in
mean AUPRC, by 0.070 on FlexMDM and 0.094 on DreamOn, and on all three
operations, while Detached VEDI and Repair SFT stay close to Base. On DreamOn
the gap remains when 25\% to 75\% of the input is masked (0.076 to 0.062).
The selector loss therefore adds an edit-location signal that reconstruction
alone lacks, changing the backbone representation that generation
relies on.

\subsection{What Does Edit-Structured Supervision Buy?}
\label{sec:analysis_benefits}

We next ask what VEDI trades away for its gains and how it scales.

\begin{figure}[H]
  \centering
  \includegraphics[width=0.90\linewidth]{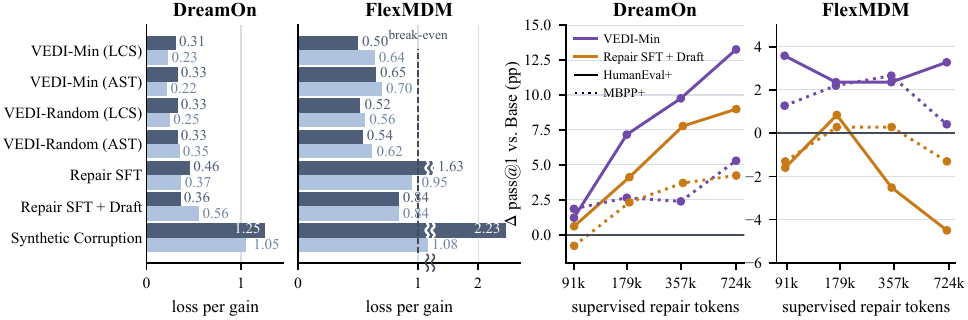}
  \vspace{-8pt}
  \caption{\textbf{Task retention and scaling with supervised repair tokens.}
Left: $L_w/G_w$ on DreamOn and FlexMDM; dark and light bars are task- and
token-weighted, and the dashed line marks break-even. Right: pass@1 change
from Base as supervised repair tokens increase. Purple
is VEDI-Min and orange is Repair SFT + Draft; solid and dotted lines are
HumanEval+ and MBPP+.}
  \label{fig:benefit-scaling}
\end{figure}

\vspace{-4pt}
\paragraph{Task-level gains and losses.}
An average gain can hide regressions, while counting regressions alone favors
arms that barely change the model. We therefore report lost mass per unit of
gained mass, $L_w/G_w$, where $G_w=\sum_i w_i[p_i-p_i^0]_+$,
$L_w=\sum_i w_i[p_i^0-p_i]_+$, $p_i^0$ and $p_i$ are the Base and
post-training pass rates on task $i$, and $w_i$ is $1$ (task-weighted) or the
task's rewritten-token count (token-weighted). Since $G_1-L_1$ is the net
pass-rate change, the ratio fixes how this change splits into gains and
losses. On both backbones and under both weightings, every VEDI variant has a
lower ratio than Repair SFT and Repair SFT + Draft
(Figure~\ref{fig:benefit-scaling}, left), with the widest gap on FlexMDM
(0.50 to 0.65 vs.\ 0.84 to 1.63, task-weighted). VEDI thus gives up less
existing capability per unit of new capability.

\vspace{-4pt}
\paragraph{Scaling with supervised repair tokens.}
At every measured budget of supervised repair tokens, VEDI stays above Base
on both HumanEval+ and MBPP+ for both backbones
(Figure~\ref{fig:benefit-scaling}, right). On DreamOn, its HumanEval+ gain
grows faster than that of Repair SFT + Draft. On FlexMDM, VEDI stays positive
while Repair SFT + Draft ends below Base on both suites. The advantage is
thus robustness across budgets, not monotonic scaling on every benchmark.

\vspace{-4pt}
\subsection{Limitations}
\label{sec:limitations}

To our knowledge, FlexMDM and DreamOn are the only publicly released
variable-length diffusion code models; we evaluate both and add two
fixed-length models. All experiments use a single teacher and models of 7B to
8B, so evidence with other teachers and scales is still needed. We also study
only code generation. Other domains would need another way to validate repairs and a suitable
alignment. Verified repairs are skewed toward easier problems, and VEDI
changes little on the hardest ones (Appendix~\ref{app:repaired}). Edit
locations become more readable in the backbone; how generation uses this
information is left for future work. Finally, we use a fixed offline
collection of failures and repairs and do not test whether refreshing it as
the student changes brings further gains.

%% file: sec/07_conclusion.tex
\section{Conclusion}
\label{sec:conclusion}

We introduced Verified Edit Distillation (VEDI), which turns
execution-verified repairs of a model's own failures into supervision over
what to preserve, replace, delete, and insert. On FlexMDM and DreamOn, VEDI improves over Base on every benchmark and yields
the largest average gain among the compared training methods, and on the
fixed-length Dream-Coder and DiffuCoder it is also the best trained method on
every benchmark. Controlled
comparisons indicate that these gains depend on edit targets matched to the
student's own failures: targets written without seeing the failure, whether
a reference or a teacher solution, and synthetic corruptions fall short of VEDI. Together, these results suggest
that verified, failure-specific edit transitions provide a more effective
post-training signal than learning only from successful endpoints. Extending
this approach beyond code and to other teachers and model scales is an
important direction for future work.

%% file: sec/08_reproducibility.tex
\subsection*{Reproducibility statement}
We document model and dataset revisions, rollout and repair-generation
settings, validation policies, edit-alignment conventions, and training
hyperparameters in the main text and appendices. Versioned provenance artifacts
record corpus, quarantine, rollout, verdict, and repair hashes. Code and
configurations are available at \url{https://github.com/oy6uns/vedi}.

%% file: sec/09_ai_use.tex
\subsection*{AI use statement}
Generative AI tools were used to assist with literature search, research discussion, manuscript
drafting and editing, and software implementation. All AI-assisted mathematical
arguments, literature claims, code, experiments, and manuscript text were
reviewed by the authors; software changes were tested, and empirical claims are
derived from versioned experiment artifacts. The authors take responsibility
for the final content, claims, and artifacts.

%% file: sec/c_implementation.tex
\section{Implementation Details}
\label{app:implementation}

Within each backbone, all arms start from the same released checkpoint
and differ only in the intervention specified in
Section~\ref{sec:experimental_baselines}.

\subsection{Backbone-Specific Edit-Region Reconstruction}
\label{app:backbone_reconstruction}

\begin{figure}[H]
  \centering
  \includegraphics[width=\linewidth]{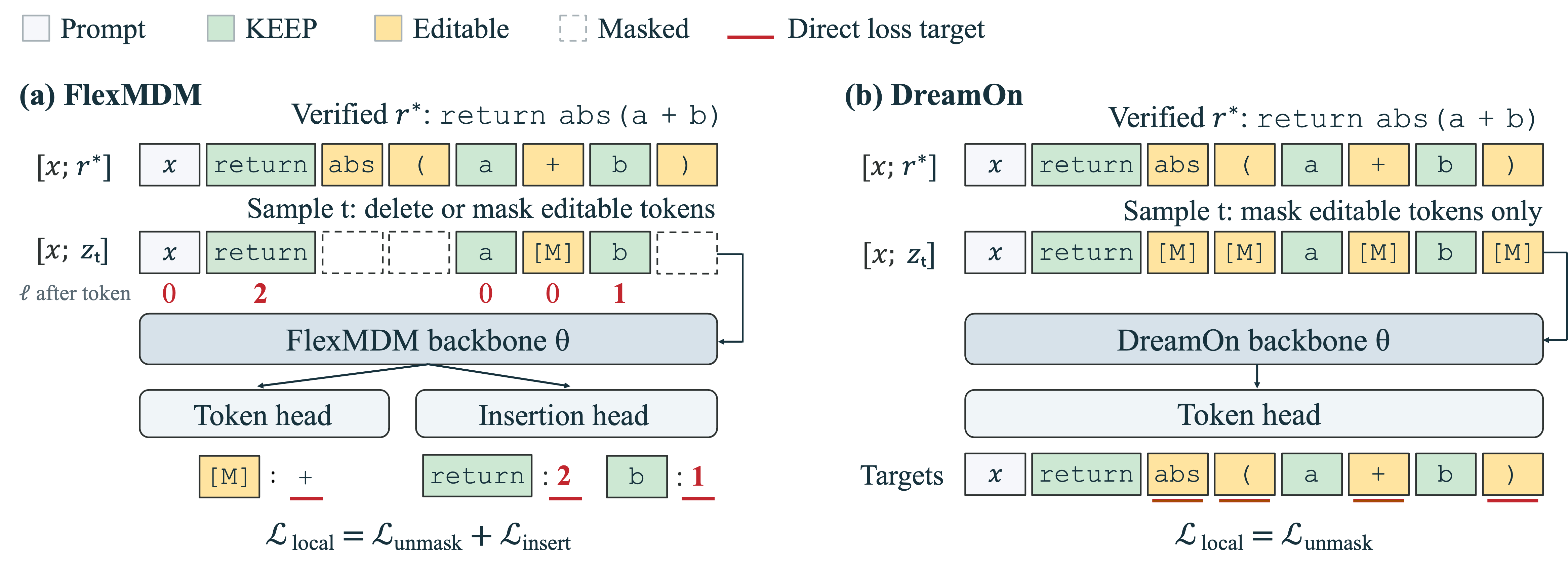}
  \caption{\textbf{Backbone-specific edit-region reconstruction.} FlexMDM
  reconstructs editable tokens and gaps with its token and insertion heads;
  DreamOn applies its token-reconstruction objective to masked edit positions
  on a repair-length canvas.}
  \label{fig:backbone_reconstruction}
\end{figure}

The local reconstruction loss of Equation~\ref{eq:local-loss} is instantiated
with each backbone's own denoising objective
(Figure~\ref{fig:backbone_reconstruction}). In both backbones, reconstruction
operates on the selected repair $r^*$: prompt and \textsc{Keep} positions are
given as context and receive no loss, and only remasked and inserted positions
of $r^*$ are corrupted. Tokens labeled \textsc{Delete} do not appear in $r^*$,
so they are supervised only through the EditSelector.

\paragraph{FlexMDM.} $q_t$ deletes or masks editable repair tokens, and
$\mathcal{L}^{\mathrm{bb}}_t=\mathcal{L}_{\mathrm{unmask}}+\mathcal{L}_{\mathrm{insert}}$.
The token head reconstructs masked positions, and the insertion head predicts
how many deleted tokens belong at each gap of $z_t$.

\paragraph{DreamOn.} $q_t$ masks each editable position of a canvas of length
$|r^*|$ with probability $t\sim\mathcal{U}(0,1)$, and
$\mathcal{L}^{\mathrm{bb}}_t=\mathcal{L}_{\mathrm{unmask}}$ is DreamOn's
$1/t$-weighted masked cross-entropy. Because the canvas already has the
repair's length, this surrogate does not supervise DreamOn's
\texttt{[expand]} and \texttt{[delete]} states; at inference, the original
sampler still uses them.

\subsection{Failure and Repair Collection}
\label{app:collection}

We use the 11,255 TACO problems whose prompt fits a 768-token
prompt-and-generation budget, and sample two programs per problem from each
released student. FlexMDM draws both samples with the decoding settings in
Table~\ref{tab:eval_config}. DreamOn decoding at temperature 0.1 is
deterministic, so we draw one program at temperature 0.1 and one at 0.3,
otherwise with the settings in Table~\ref{tab:eval_config}. For DreamOn we
drop empty programs and, within a problem, programs identical to an earlier
sample. The teacher, Qwen2.5-Coder-32B-Instruct, receives the prompt in
Appendix~\ref{app:prompt_templates} and samples $K=4$ candidate repairs per
failure with temperature 0.6, top-$p$ 0.95, and at most 768 new tokens. A
candidate is kept only if it passes all tests, and an alignment is kept only
if applying the derived targets exactly reconstructs the repair.
Table~\ref{tab:collection} reports the resulting counts.

\begin{table}[H]
  \centering
  \caption{\textbf{Collected failures and verified transitions.} Coverage is
  over all failures in both splits. DreamOn counts are after removing empty
  and duplicate programs. Length changes are measured in student tokens over
  all verified transitions.}
  \label{tab:collection}
  \vspace{6pt}
  \small
  \begin{tabular}{@{}lrr@{}}
    \toprule
                                     & FlexMDM & DreamOn \\
    \midrule
    Training programs (pass / fail)  & 2,470 / 18,374 & 2,469 / 16,279 \\
    Validation programs (pass / fail)& 208 / 1,458    & 206 / 1,295 \\
    Failures with $\geq 1$ verified repair & 6,938 (34.98\%) & 7,127 (40.55\%) \\
    Training / validation transitions & 6,432 / 506  & 6,600 / 527 \\
    Training rows (repairs + identity) & 8,902        & 9,069 \\
    Transitions that change length   & 96.7\%         & 97.5\% \\
    \bottomrule
  \end{tabular}
\end{table}

\subsection{Training and Evaluation}
\label{app:training}

\begin{table}[H]
  \centering
  \caption{\textbf{Optimization settings shared across arms and backbones.}
  The EditSelector learning rate applies only to VEDI arms.}
  \label{tab:train_config}
    \vspace{6pt}
  \small
  \setlength{\tabcolsep}{6pt}
  \renewcommand{\arraystretch}{1.08}
  \begin{tabular}{@{}lr@{}}
    \toprule
    Setting & Value \\
    \midrule
    Optimizer & AdamW \\
    $(\beta_1,\beta_2)$ & $(0.9,0.95)$ \\
    Weight decay & 0.01 \\
    Learning-rate schedule & 10\% linear warmup, then constant \\
    Backbone learning rate & $1\times10^{-5}$ \\
    EditSelector learning rate & $1\times10^{-4}$ \\
    Micro-batch size $\times$ gradient accumulation & $1\times16$ \\
    Parameter updates & 1,114 \\
    Maximum sequence length & 1,024 \\
    Numerical precision & bfloat16 \\
    Checkpoint interval & 200 updates \\
    Training seeds & 42, 231, 10234 \\
    \bottomrule
  \end{tabular}
\end{table}
 \vspace{6pt}

\begin{table}[H]
  \centering
  \caption{\textbf{Generation and evaluation configuration.} EvalPlus reuses
  the corresponding HumanEval or MBPP generations. DreamOn's response length
  is further capped so that it never exceeds FlexMDM's response slots under
  the same sequence budget.}
  \label{tab:eval_config}
  \vspace{6pt}
  \small
  \setlength{\tabcolsep}{6pt}
  \renewcommand{\arraystretch}{1.08}
  \begin{tabular}{@{}lcc@{}}
    \toprule
    Decoding & FlexMDM & DreamOn \\
    \midrule
    Temperature & 0.1 & 0.1, top-$p$ 0.9 \\
    Denoising steps & 512 & One token per step until no mask remains \\
    Length control & Insertion head, power $\bar a=2.9$ &
      \texttt{[expand]} / \texttt{[delete]} \\
    Initial mask length & -- & 128 \\
    Maximum response length & Sequence budget & 256 (128 + 128 expand budget) \\
    \bottomrule
  \end{tabular}

  \vspace{8pt}
  \begin{tabular}{@{}lccc@{}}
    \toprule
    Evaluation & TACO & HumanEval & MBPP \\
    \midrule
    Evaluated problems & 803 & Full benchmark & Full benchmark \\
    Samples per problem (FlexMDM / DreamOn) & 4 / 4 & 8 / 4 & 4 / 4 \\
    Sequence budget (prompt + response) & 768 & 768 & 1,100 \\
    EvalPlus test suite & -- & HumanEval+ & MBPP+ \\
    \bottomrule
  \end{tabular}
  \vspace{2pt}
\end{table}

Table~\ref{tab:train_config} lists the optimization settings, which are
shared across arms and backbones. Unless noted, every arm is trained for 1,114 updates of 16
examples each, about two epochs over the verified repairs and identity targets
of its backbone (2.03 epochs on FlexMDM and 1.97 on DreamOn after dropping the
113 and 27 rows that exceed 1,024 tokens). We save a checkpoint every 200
updates and at the final update. The checkpoint is selected on two frozen
subsets of the TACO validation split: the 64 problems with the smallest task
identifiers, and the first 32 problems that the
backbone's \textsc{Base} solves at least once. We choose the checkpoint with
the most passing programs, breaking ties by fewer problems that \textsc{Base}
solves but the candidate does not. 
Table~\ref{tab:eval_config} lists decoding and evaluation settings.

\subsection{Baselines and Controls}
\label{app:baselines}

\paragraph{Reference SFT and Repair SFT.} The backbone's masked-diffusion
objective is applied to the full reference or repair, with the prompt left
unmasked. The reference is the first reference solution, in dataset order,
that passes the problem's tests.

\paragraph{Repair SFT + Draft.} As Repair SFT, but the failed program is
inserted into the prompt with the draft-conditioning template in
Appendix~\ref{app:prompt_templates}.

\paragraph{Reference ProSeCo.} Following~ \cite{schiff2026proseco}, each
update adds a second forward pass with tied weights. The first pass's argmax
predictions, with \texttt{[MASK]} excluded, replace every response token of
the noised input, and the second pass is trained toward the reference. The
correction loss is added to the native loss with weight 1, and the hand-off
between the passes is detached. The corrector's input is thus the model's own
prediction at noise level $t$, not a completed student draft. On FlexMDM,
whose forward process deletes positions, the correction covers only retained
positions; deleted positions are supervised by the insertion head alone.

\paragraph{Reference Edit.} The student failure is aligned with the reference
instead of the repair, and the VEDI objective is applied unchanged.

\paragraph{Synthetic Corruption.} Each verified repair is corrupted by
FlexMDM's forward process $q_t$, which deletes some tokens and masks others,
and the corrupted program replaces the student failure. The noise level $t$
is set per example by bisection so that the corruption's normalized edit
ratio matches that of the real failure (median absolute gap 0.004 on FlexMDM
and 0.006 on DreamOn). Edit targets are read off the corruption, so they
contain \textsc{Keep}, \textsc{Remask}, and \textsc{Insert} but never
\textsc{Delete}; the selector and local reconstruction are unchanged.

\paragraph{Random-Region Reconstruction.} The selector targets are unchanged,
but the reconstruction region is replaced by random spans of the repair with
the same number and lengths as the true edit spans. The random regions still
cover 69\% (DreamOn) and 64\% (FlexMDM) of the true edit tokens.

\paragraph{Detached VEDI.} A stop-gradient is placed between the failed-state
backbone representation and the EditSelector; the selector and
reconstruction paths are otherwise unchanged.

%% file: sec/d_additional_results.tex
\section{Additional Results}
\label{app:results}

\subsection{Minimum-Edit vs.\ Random Repair Selection}
\label{app:min_random}

VEDI-Min and VEDI-Random exchange rank across backbones and benchmarks in
Table~\ref{tab:main_results}. VEDI-Min is higher on six of the ten backbone--benchmark
pairs, including the HumanEval family for both backbones, whereas VEDI-Random
is higher on the remaining four, including FlexMDM TACO and the FlexMDM MBPP
family. Minimum-edit selection alone therefore does not explain VEDI's gains;
we use it as a deterministic default rather than as a universally better
selection rule.

The two rules nonetheless produce different training targets. Across the
6,432 repaired training failures, a uniform draw selects a repair whose text
differs from the minimum-edit repair on 31.2--32.0\% of examples across the
three seeds (31.7\% on average). Relative to VEDI-Min, the random targets
require 3.35--3.58\% more reconstruction tokens. The comparison thus changes
about one third of the repair texts while only slightly increasing the total
amount reconstructed, so its mixed ranking is not explained by Random
receiving a much larger supervision budget.

\subsection{AST vs.\ LCS Alignment}
\label{app:ast_lcs}

\paragraph{How the alignments differ.}
Our AST alignment is an AST--token hybrid rather than a tree-edit-distance
objective. When both programs parse as Python, it partitions each into
statements, compound headers, and the filler spans between them. It first
matches spans with formatting-insensitive AST keys and then performs a token
diff only within the matched or replaced statement blocks. This structural
seeding prevents common tokens such as indentation, parentheses, or
\texttt{return} from being matched across unrelated statements. If either
program does not parse, it falls back to a whole-sequence token diff.

Exact LCS instead ignores syntax and computes a deterministic longest common
subsequence over student-tokenizer IDs with Hunt--Szymanski alignment. Tokens
on the subsequence become \textsc{Keep} anchors; unmatched intervals become
\textsc{Remask}, \textsc{Delete}, or insertion targets according to their
relative lengths. LCS therefore maximizes the number of preserved tokens and
also handles syntactically invalid drafts, whereas the AST hybrid favors
statement-local correspondence and can preserve fewer tokens than the global
optimum.

\begin{table}[H]
  \centering
  \caption{\textbf{AST-hybrid versus exact-LCS alignment.} Three-seed mean
  pass@1 (\%). Bold marks the better alignment under the same backbone and
  selection rule.}
  \label{tab:ast_lcs}
   \vspace{6pt}
  \small
  \setlength{\tabcolsep}{4.5pt}
  \begin{tabular}{llrrrrr}
    \toprule
    Alignment & Selection & TACO & HE & HE+ & MBPP & MBPP+ \\
    \midrule
    \rowcolor{gray!14}\multicolumn{7}{l}{\textit{DreamOn (7B)}} \\
    AST & Min    & 3.90 & 60.92 & 58.18 & \textbf{73.10} & 61.20 \\
    LCS & Min    & \textbf{4.65} & \textbf{64.84} & \textbf{60.87} & 72.75 & \textbf{63.58} \\
    AST & Random & 4.57 & 61.94 & 58.64 & \textbf{72.75} & 61.02 \\
    LCS & Random & \textbf{4.73} & \textbf{62.80} & \textbf{59.50} & 72.57 & \textbf{62.70} \\
    \midrule
    \rowcolor{gray!14}\multicolumn{7}{l}{\textit{FlexMDM (8B)}} \\
    AST & Min    & \textbf{3.77} & 53.05 & 49.89 & 66.75 & 57.98 \\
    LCS & Min    & 3.54 & \textbf{54.42} & \textbf{51.04} & \textbf{67.50} & \textbf{58.05} \\
    AST & Random & 3.51 & 53.30 & 49.77 & 67.37 & 58.16 \\
    LCS & Random & \textbf{3.70} & \textbf{53.76} & \textbf{50.67} & \textbf{68.28} & \textbf{58.69} \\
    \bottomrule
  \end{tabular}
\end{table}
\vspace{6pt}

LCS outperforms the AST hybrid in 17 of the 20 backbone, selection-rule, and
benchmark combinations in Table~\ref{tab:ast_lcs}. The three exceptions are
DreamOn MBPP under both rules and FlexMDM TACO under minimum-edit selection,
each by less than 0.4 points. We therefore use LCS in all main experiments.
The choice of alignment does not change the conclusions that VEDI improves
over Base or that the two selection rules exchange rank across benchmarks.

\subsection{Sharpening versus Reach}
\label{app:passk}

A higher pass@1 can come from solving new problems or from concentrating
probability on programs the base model could already sample. We separate the
two on FlexMDM with pass@$k$ up to $k=8$ on HumanEval and $k=4$ on MBPP,
using the unbiased estimator of \citet{chen2021codex}
(Table~\ref{tab:passk}). We omit DreamOn, whose samples at temperature 0.1
are nearly identical, so its pass@$k$ equals pass@1.

\begin{table}[H]
  \centering
  \caption{\textbf{Pass@$k$ on FlexMDM HumanEval and MBPP.} Three-seed mean
  (\%). Trained arms draw 8 samples per HumanEval problem and 4 per MBPP
  problem}
  \label{tab:passk}
  \vspace{6pt}
  \small
  \begin{tabular}{lrrrrrrr}
    \toprule
    & \multicolumn{4}{c}{HumanEval} & \multicolumn{3}{c}{MBPP} \\
    \cmidrule(lr){2-5}\cmidrule(l){6-8}
    Arm & $k{=}1$ & $k{=}2$ & $k{=}4$ & $k{=}8$ & $k{=}1$ & $k{=}2$ & $k{=}4$ \\
    \midrule
    Base                 & 50.00 & 65.21 & 76.93 & 85.27 & 64.00 & 76.12 & 83.12 \\
    Synthetic Corruption & 44.82 & 59.23 & 71.06 & 79.27 & 63.45 & 74.44 & 81.13 \\
    Repair SFT           & 47.76 & 62.86 & 74.73 & 83.27 & 64.40 & 76.28 & 82.98 \\
    Repair SFT + Draft   & 48.21 & 63.65 & 75.44 & 83.31 & 65.10 & 77.00 & \textbf{83.69} \\
    \midrule
    \rowcolor{VEDIRow}VEDI-Min (AST)       & 53.05 & 67.82 & 78.31 & 85.04 & 66.75 & 77.63 & 83.33 \\
    \rowcolor{VEDIRow}VEDI-Min (LCS)       & \textbf{54.42} & \textbf{69.19} & \textbf{79.42} & \textbf{85.90}
                         & \textbf{67.50} & \textbf{77.85} & 83.25 \\
    \bottomrule
  \end{tabular}
\end{table}

\pagebreak
VEDI-Min raises HumanEval pass@1 by 4.42 points, and its lead narrows as $k$
grows ($+3.98$, $+2.49$, and $+0.63$ at $k=2,4,8$), leaving pass@8 close to
Base. Full-rewrite training and Synthetic Corruption instead stay below Base
at $k=8$ (Repair SFT $-2.00$, Repair SFT + Draft $-1.96$, Synthetic
Corruption $-6.00$): they no longer solve, within eight samples, some
problems the base model solves. On MBPP, VEDI-Min's lead narrows the same way
($+3.50$, $+1.73$, and $+0.13$ at $k=1,2,4$). Synthetic Corruption again ends
below Base ($-1.99$ at $k=4$), whereas the two full-rewrite arms end within
0.6 points of it ($-0.14$ and $+0.57$). VEDI therefore concentrates
probability on solutions the base model can already reach without losing
them, whereas synthetic failures lose some on both benchmarks and
full-rewrite training loses some on HumanEval. Because the base model already
reaches most HumanEval problems within eight samples, this benchmark cannot
test whether VEDI adds new capability.

%% file: sec/g_additional_experiments.tex
\subsection{Target Source and Training Objective}
\label{app:scratch}

Section~\ref{sec:results_reference} compares reference and repair targets.
These differ in two ways: whether the target was written for the failure, and
who wrote it. To separate the two, we add targets that the same teacher writes
without seeing the failure. A \emph{teacher solution} is written by the
teacher from scratch, from the problem alone, and is verified by execution in
the same way as a repair. \textsc{Teacher-Solution SFT} trains on it as a full response, and
\textsc{Teacher-Solution Edit} aligns the student failure with it and applies the VEDI
objective. Teacher-Solution SFT is thus sequence-level distillation
\citep{kim2016sequence} of execution-verified teacher solutions. \textsc{RFT}
follows rejection sampling fine-tuning \citep{yuan2023rft}: it trains only on
the student's own passing programs, oversampled to the same number of updates
as the other arms.

Teacher coverage differs between the two settings: not every failure with
a verified repair also has a verified teacher solution for its problem.
Training each arm on its own set would confound the target with the training
data. The four arms that cross
target and objective (Teacher-Solution SFT, Teacher-Solution Edit, Repair SFT,
VEDI) are therefore trained on the intersection, the failures that have both
(5,104 of 6,432 on FlexMDM and 5,424 of 6,600 on DreamOn), together with the
same passing student programs as in the main experiments (2,470 and 2,469),
for the same number of updates. Repair SFT and VEDI are retrained on this
subset, so their scores differ slightly from Table~\ref{tab:main_results}.

\begin{table}[H]
  \centering
  \caption{\textbf{Target source and training objective.} Pass@1 (\%), mean
  $\pm$ standard deviation over three seeds. \emph{Target}: a teacher solution
  written without seeing the failure (Teacher sol.), a teacher repair of the
  failure (Repair), or the student's own passing programs (Student).
  \emph{Objective}: full-response SFT or the VEDI edit objective. Bold marks
  the highest trained arm. Base is repeated from Table~\ref{tab:main_results}. T-S SFT and T-S Edit denote Teacher-Solution SFT and Teacher-Solution Edit.}
  \label{tab:scratch}
  \vspace{6pt}
  \small
  \setlength{\tabcolsep}{4pt}
  \begin{tabular}{@{}lllrrrrr@{}}
    \toprule
    Method & Target & Objective & TACO & HE & HE+ & MBPP & MBPP+ \\
    \midrule
    \rowcolor{gray!14}\multicolumn{8}{l}{\textit{FlexMDM (8B)}} \\
    Base & -- & -- & 1.93 & 50.00 & 46.57 & 64.00 & 54.35 \\
    T-S SFT & Teacher sol. & SFT & 2.63\,{\scriptsize$\pm$0.20} & 47.87\,{\scriptsize$\pm$0.77} & 44.05\,{\scriptsize$\pm$0.35} & 63.56\,{\scriptsize$\pm$0.59} & 54.25\,{\scriptsize$\pm$0.39} \\
    T-S Edit & Teacher sol. & Edit & 2.69\,{\scriptsize$\pm$0.30} & 45.96\,{\scriptsize$\pm$1.18} & 42.54\,{\scriptsize$\pm$0.84} & 63.51\,{\scriptsize$\pm$2.91} & 54.54\,{\scriptsize$\pm$1.76} \\
    RFT & Student & SFT & 2.44\,{\scriptsize$\pm$0.24} & 45.68\,{\scriptsize$\pm$0.61} & 42.35\,{\scriptsize$\pm$0.88} & 62.15\,{\scriptsize$\pm$0.40} & 52.78\,{\scriptsize$\pm$1.64} \\
    Repair SFT & Repair & SFT & 2.87\,{\scriptsize$\pm$0.18} & 46.11\,{\scriptsize$\pm$1.16} & 42.53\,{\scriptsize$\pm$1.32} & 63.60\,{\scriptsize$\pm$0.84} & 53.70\,{\scriptsize$\pm$1.10} \\
    \midrule
    \rowcolor{VEDIRow}VEDI & Repair & Edit & \textbf{3.22}\,{\scriptsize$\pm$0.16} & \textbf{53.28}\,{\scriptsize$\pm$1.77} & \textbf{49.89}\,{\scriptsize$\pm$2.02} & \textbf{66.78}\,{\scriptsize$\pm$2.93} & \textbf{57.63}\,{\scriptsize$\pm$2.36} \\
    \midrule
    \rowcolor{gray!14}\multicolumn{8}{l}{\textit{DreamOn (7B)}} \\
    Base & -- & -- & 3.11 & 52.44 & 48.17 & 70.37 & 58.99 \\
    T-S SFT & Teacher sol. & SFT & 2.24\,{\scriptsize$\pm$0.33} & 60.16\,{\scriptsize$\pm$1.76} & 55.89\,{\scriptsize$\pm$1.27} & 73.46\,{\scriptsize$\pm$1.33} & 60.93\,{\scriptsize$\pm$0.85} \\
    T-S Edit & Teacher sol. & Edit & 2.57\,{\scriptsize$\pm$0.26} & 56.50\,{\scriptsize$\pm$1.27} & 52.85\,{\scriptsize$\pm$0.35} & 72.49\,{\scriptsize$\pm$1.21} & 60.58\,{\scriptsize$\pm$0.00} \\
    RFT & Student & SFT & 3.78\,{\scriptsize$\pm$0.26} & 53.05\,{\scriptsize$\pm$1.22} & 50.20\,{\scriptsize$\pm$0.93} & 71.96\,{\scriptsize$\pm$2.10} & 59.52\,{\scriptsize$\pm$0.70} \\
    Repair SFT & Repair & SFT & 3.86\,{\scriptsize$\pm$0.66} & 56.50\,{\scriptsize$\pm$1.96} & 53.66\,{\scriptsize$\pm$1.61} & \textbf{73.81}\,{\scriptsize$\pm$1.73} & \textbf{61.99}\,{\scriptsize$\pm$1.25} \\
    \midrule
    \rowcolor{VEDIRow}VEDI & Repair & Edit & \textbf{4.36}\,{\scriptsize$\pm$0.22} & \textbf{61.59}\,{\scriptsize$\pm$0.61} & \textbf{59.15}\,{\scriptsize$\pm$0.61} & 71.96\,{\scriptsize$\pm$1.32} & 61.82\,{\scriptsize$\pm$0.31} \\
    \bottomrule
  \end{tabular}
\end{table}

Table~\ref{tab:scratch} shows two results. First, under full rewriting the
two teacher-written targets are not consistently ordered: Teacher-Solution SFT is higher
than Repair SFT on HumanEval and HumanEval+ on both backbones, Repair SFT is
higher on TACO on both backbones, and MBPP+ differs by backbone. The advantage
of Repair SFT over Reference SFT in Section~\ref{sec:results_reference} can
therefore be explained by the target being written by the teacher. Second,
under the edit objective the target needs to be a repair of the failure.
Teacher-Solution Edit and VEDI share the teacher, the objective, and the training
failures, and differ only in whether the teacher saw the failure; VEDI is
higher by 7.35 (FlexMDM) and 6.30 (DreamOn) HumanEval+ points. VEDI is the
highest arm on every benchmark except DreamOn MBPP and MBPP+, and it is the
only arm that improves over Base on all five benchmarks on both backbones.

\paragraph{Cost and a budget-matched baseline.}
VEDI needs student rollouts to collect failures, and they dominate its cost: on
FlexMDM, rollouts take 88\% of the GPU-hours, the teacher 7\%, and training 5\%
(Table~\ref{tab:cost}). A teacher-solution baseline needs no rollouts, so we
ask whether the same budget is better spent on more teacher solutions. We
train two further Teacher-Solution SFT variants that use no student output. In
the first, the teacher writes 4 candidate solutions for every training problem
(12,763 training examples). In the second, it writes 32 candidates (61,596
examples) and training is extended until the total cost matches that of VEDI
(83.47 against 84.00 GPU-hours).

\begin{table}[H]
  \centering
  \caption{\textbf{Cost and budget-matched comparison on FlexMDM.} GPU-hours
  are summed over three seeds. Pass@1 (\%), mean $\pm$ standard deviation over
  three seeds. The first four rows repeat Table~\ref{tab:scratch}; T-S SFT
  there is trained on the problems of the collected failures, so its cost
  includes the rollouts. The last two rows use 4 or 32 teacher candidates per
  problem and no student output.}
  \label{tab:cost}
  \vspace{6pt}
  \footnotesize
  \setlength{\tabcolsep}{2.2pt}
  \begin{tabular}{@{}lrrrrrrrrr@{}}
    \toprule
    & \multicolumn{4}{c}{GPU-hours} & \multicolumn{5}{c}{Pass@1} \\
    \cmidrule(lr){2-5}\cmidrule(l){6-10}
    Method & Rollout & Teacher & Train & Total & TACO & HE & HE+ & MBPP & MBPP+ \\
    \midrule
    \rowcolor{VEDIRow}VEDI & 74.07 & 5.65 & 4.28 & 84.00 & \textbf{3.22}{\tiny$\pm$0.16} & \textbf{53.28}{\tiny$\pm$1.77} & \textbf{49.89}{\tiny$\pm$2.02} & \textbf{66.78}{\tiny$\pm$2.93} & \textbf{57.63}{\tiny$\pm$2.36} \\
    Repair SFT & 74.07 & 5.65 & 2.55 & 82.27 & 2.87{\tiny$\pm$0.18} & 46.11{\tiny$\pm$1.16} & 42.53{\tiny$\pm$1.32} & 63.60{\tiny$\pm$0.84} & 53.70{\tiny$\pm$1.10} \\
    T-S SFT & 74.07 & 0.96 & 2.55 & 77.58 & 2.63{\tiny$\pm$0.20} & 47.87{\tiny$\pm$0.77} & 44.05{\tiny$\pm$0.35} & 63.56{\tiny$\pm$0.59} & 54.25{\tiny$\pm$0.39} \\
    RFT & 74.07 & 0 & 2.46 & 76.53 & 2.44{\tiny$\pm$0.24} & 45.68{\tiny$\pm$0.61} & 42.35{\tiny$\pm$0.88} & 62.15{\tiny$\pm$0.40} & 52.78{\tiny$\pm$1.64} \\
    \midrule
    T-S SFT, 4 cand. & 0 & 1.33 & 4.22 & 5.55 & 2.71{\tiny$\pm$0.16} & 46.68{\tiny$\pm$0.91} & 43.43{\tiny$\pm$1.10} & 63.10{\tiny$\pm$0.40} & 54.06{\tiny$\pm$0.73} \\
    T-S SFT, 32 cand. & 0 & 10.63 & 72.84 & 83.47 & 2.65{\tiny$\pm$0.16} & 44.82{\tiny$\pm$3.43} & 41.91{\tiny$\pm$3.47} & 59.57{\tiny$\pm$3.48} & 51.28{\tiny$\pm$3.54} \\
    \bottomrule
  \end{tabular}
\end{table}

Neither variant reaches VEDI. With 4 candidates and no rollouts,
Teacher-Solution SFT matches the two full-rewrite arms at about 7\% of their
cost, so for full rewriting the rollouts are not needed. Spending VEDI's
budget on more teacher solutions does not help further: the 32-candidate
variant is below the 4-candidate variant on all five benchmarks and 7.98
HumanEval+ points below VEDI. The failures that VEDI pays to collect
are thus used more effectively as edit supervision than the same budget spent
on additional teacher solutions.

\subsection{Fixed-Length Backbones}
\label{app:fixed-length}

VEDI's edit supervision does not require the backbone to have insertion or
deletion operations. We apply the same pipeline to two fixed-length diffusion
code models, Dream-Coder 7B \citep{xie2025dreamcoder} and DiffuCoder 7B
\citep{gong2025diffucoder}: failures are sampled from each model, repaired by
the same teacher, and aligned with the same exact LCS
(Table~\ref{tab:fixed_collection}). On both models, T-S SFT, Repair SFT, and
VEDI are trained on the same failures, those that also have a verified teacher
solution, as in Appendix~\ref{app:scratch}.

\begin{table}[H]
  \centering
  \caption{\textbf{Collected failures and verified repairs for the
  fixed-length backbones.} Two programs are sampled per training problem.}
  \label{tab:fixed_collection}
  \vspace{6pt}
  \small
  \begin{tabular}{@{}lrr@{}}
    \toprule
    & Dream-Coder & DiffuCoder \\
    \midrule
    Training problems & 10,425 & 10,425 \\
    Sampled programs & 20,850 & 20,850 \\
    Failures sent to the teacher & 14,037 & 14,167 \\
    Failures with $\geq 1$ verified repair & 5,163 (36.8\%) & 5,134 (36.2\%) \\
    Training rows (repairs + identity) & 6,553 (4,115 + 2,438) & 7,947 (5,107 + 2,840) \\
    Transitions that change length & 93.2\% & 92.0\% \\
    \bottomrule
  \end{tabular}
\end{table}

\paragraph{Training.} The selector and its labels are unchanged. The
selector reads the failed draft and predicts \textsc{Keep}, \textsc{Remask},
or \textsc{Delete} for each draft token and \textsc{Insert} for each gap. The
labels are used only as a training signal, so the model never has to execute an
insertion or a deletion. Reconstruction is carried out in the coordinates of
the repair: deleted draft tokens do not appear on the canvas, and remasked or
inserted spans become as many mask positions as the repair has tokens there.
The training canvas is the prompt, the target, and one end-of-sequence token,
for both Repair SFT and VEDI; it is not padded to a fixed length, so the length
of the failed draft does not constrain it. The reconstruction loss is the
model's own masked-token loss, applied to the edit region and the final
end-of-sequence token with the prompt and \textsc{Keep} tokens left unmasked,
and the selector loss is added with unit weight. Repair SFT applies the same
loss to the whole target.

\paragraph{Generation.} Every arm receives only the problem and generates
on a fixed response canvas of 512 tokens with the Fast-dLLM sampler
\citep{wu2025fastdllm}; the response is read up to the first end-of-sequence
token. Table~\ref{tab:fixed_config} lists the settings, which are the same for
the two models. Checkpoint selection and evaluation use the same validation
subsets (Appendix~\ref{app:training}) and benchmark problems
(Table~\ref{tab:eval_config}) as the variable-length backbones.

\begin{table}[H]
  \centering
  \caption{\textbf{Generation settings for the fixed-length backbones.} The
  same settings are used for Dream-Coder and DiffuCoder.}
  \label{tab:fixed_config}
  \vspace{6pt}
  \small
  \setlength{\tabcolsep}{6pt}
  \renewcommand{\arraystretch}{1.08}
  \begin{tabular}{@{}lccc@{}}
    \toprule
    & Failure collection & Checkpoint selection & Evaluation \\
    \midrule
    Sampler & \multicolumn{3}{c}{Fast-dLLM, dual cache, block size 32} \\
    Response canvas / steps & \multicolumn{3}{c}{512 tokens / 512 (one token per step)} \\
    Temperature / top-$p$ & 0.3 / 0.95 & 0.1 / 0.9 & 0.1 / 0.9 \\
    \bottomrule
  \end{tabular}
\end{table}

\begin{table}[H]
  \centering
  \caption{\textbf{Fixed-length backbones.} Pass@1 (\%), mean $\pm$ standard
  deviation over three seeds. Bold marks the highest trained arm. T-S SFT
  denotes Teacher-Solution SFT.}
  \label{tab:fixed_length}
  \vspace{6pt}
  \small
  \setlength{\tabcolsep}{4pt}
  \begin{tabular}{@{}lrrrrr@{}}
    \toprule
    Method & TACO & HE & HE+ & MBPP & MBPP+ \\
    \midrule
    \rowcolor{gray!14}\multicolumn{6}{l}{\textit{Dream-Coder (7B)}} \\
    Base & 4.86 & 63.41 & 58.54 & 74.60 & 61.90 \\
    Reference SFT & 4.23\,{\scriptsize$\pm$0.25} & 60.98\,{\scriptsize$\pm$3.23} & 57.72\,{\scriptsize$\pm$3.57} & 70.63\,{\scriptsize$\pm$0.26} & 58.02\,{\scriptsize$\pm$0.55} \\
    T-S SFT & 3.94\,{\scriptsize$\pm$0.90} & 59.96\,{\scriptsize$\pm$1.53} & 56.30\,{\scriptsize$\pm$2.75} & 73.19\,{\scriptsize$\pm$1.33} & 59.79\,{\scriptsize$\pm$1.65} \\
    Repair SFT & 5.60\,{\scriptsize$\pm$0.43} & 61.38\,{\scriptsize$\pm$2.54} & 57.93\,{\scriptsize$\pm$2.66} & 73.90\,{\scriptsize$\pm$0.67} & 60.67\,{\scriptsize$\pm$1.00} \\
    \midrule
    \rowcolor{VEDIRow}VEDI & \textbf{6.48}\,{\scriptsize$\pm$0.12} & \textbf{68.09}\,{\scriptsize$\pm$2.14} & \textbf{63.41}\,{\scriptsize$\pm$1.06} & \textbf{73.99}\,{\scriptsize$\pm$1.25} & \textbf{61.20}\,{\scriptsize$\pm$0.61} \\
    \midrule
    \rowcolor{gray!14}\multicolumn{6}{l}{\textit{DiffuCoder (7B)}} \\
    Base & 4.98 & 73.78 & 72.56 & 70.37 & 57.67 \\
    Reference SFT & 4.65\,{\scriptsize$\pm$0.63} & 71.14\,{\scriptsize$\pm$1.27} & 68.09\,{\scriptsize$\pm$0.93} & 74.43\,{\scriptsize$\pm$1.86} & 62.61\,{\scriptsize$\pm$1.30} \\
    T-S SFT & 4.86\,{\scriptsize$\pm$0.87} & 69.11\,{\scriptsize$\pm$2.31} & 65.45\,{\scriptsize$\pm$2.82} & 74.34\,{\scriptsize$\pm$0.70} & 62.79\,{\scriptsize$\pm$1.07} \\
    Repair SFT & 5.48\,{\scriptsize$\pm$1.32} & 71.95\,{\scriptsize$\pm$1.06} & 67.68\,{\scriptsize$\pm$1.06} & 75.40\,{\scriptsize$\pm$0.70} & 63.67\,{\scriptsize$\pm$1.59} \\
    \midrule
    \rowcolor{VEDIRow}VEDI & \textbf{6.72}\,{\scriptsize$\pm$0.45} & \textbf{77.24}\,{\scriptsize$\pm$0.35} & \textbf{73.37}\,{\scriptsize$\pm$0.35} & \textbf{76.46}\,{\scriptsize$\pm$0.70} & \textbf{65.34}\,{\scriptsize$\pm$0.53} \\
    \bottomrule
  \end{tabular}
\end{table}

On both models VEDI is the highest trained arm on all five suites, and it
is the only arm above Base on HumanEval and HumanEval+
(Table~\ref{tab:fixed_length}). Its HumanEval+ margin over Repair SFT is 5.48
points on Dream-Coder and 5.69 on DiffuCoder. On Dream-Coder, every trained
arm is below Base on MBPP and MBPP+, and VEDI loses the least (0.61 and 0.70
points).

%% file: sec/e_additional_analysis.tex
\clearpage
\section{Additional Analysis}
\label{app:additional-analysis}

\subsection{Insertion-Aware vs. Fixed-Position Alignment}
\label{app:alignment}

\begin{figure}[H]
  \centering
  \begin{minipage}[b]{0.42\linewidth}
    \centering
    \includegraphics[width=\linewidth]{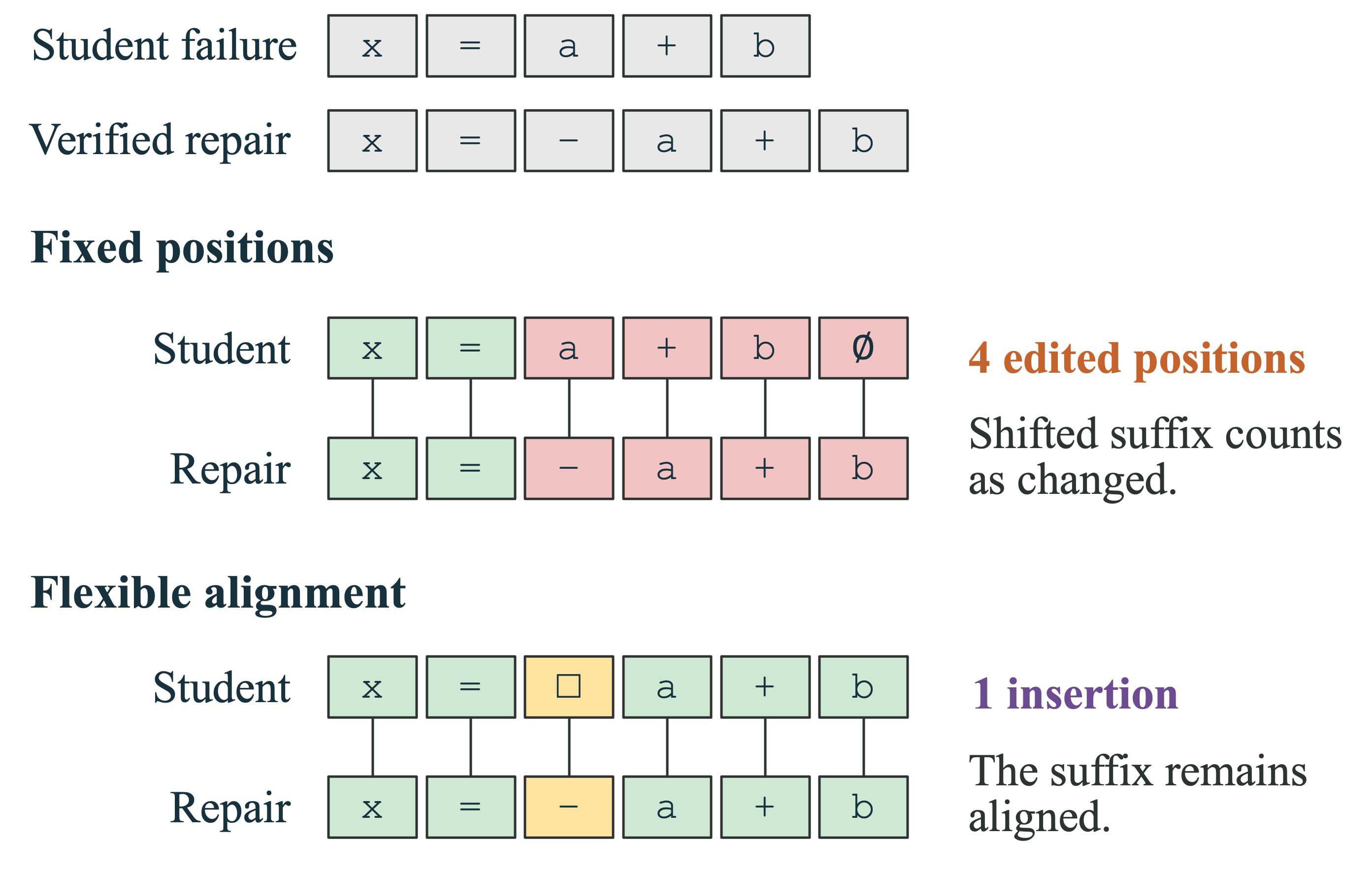}\\[2pt]
    {\small (a) Aligning one repair}
  \end{minipage}\hspace{0.04\linewidth}%
  \begin{minipage}[b]{0.397\linewidth}
    \centering
    \includegraphics[width=\linewidth]{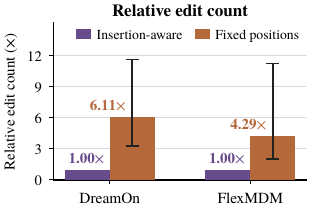}\\[2pt]
    {\small (b) Edit count across verified transitions}
  \end{minipage}
  \caption{\textbf{Flexible geometry keeps local repairs local.}
  (a) A fixed positional comparison counts the shifted suffix as rewritten,
  whereas a flexible representation expresses the same transformation as a
  single insertion and keeps the suffix aligned. (b) Edit count under fixed
  positions relative to insertion-aware alignment. Bars report medians and
  error bars span the 25th--75th percentiles over 6,600 DreamOn and 6,938
  FlexMDM verified transitions.}
  \label{fig:geometry}
  \vspace{6pt}
\end{figure}

Figure~\ref{fig:geometry} illustrates why an insertion-aware alignment is
necessary. A local insertion shifts every later token under a fixed positional
comparison, even when the suffix should be preserved
(Figure~\ref{fig:geometry}a). Across 6,938 verified FlexMDM transitions, fixed
positions count 4.29 times as many edits at the median (IQR 2.00 to 11.25).
The effect is larger across 6,600 DreamOn transitions: 6.11 times at the
median (IQR 3.29 to 11.67; Figure~\ref{fig:geometry}b). When VEDI's labels are built
position by position instead, the share of failed-program tokens labeled
\textsc{Keep} falls from 74.5\% to 39.1\% on FlexMDM and from 73.4\% to 34.0\%
on DreamOn.

\vspace{6pt}

\FloatBarrier
\subsection{Edit Size of Repair and Reference Targets}
\label{app:target-size}

Reference Edit and VEDI-Min train on the same student failures but align them
to different targets. We measure how large an edit each target requires with
the exact token LCS used by the main arms and the edit cost $C$ of
Equation~\ref{eq:vedi-min}, paired by failure. Passing rollouts are excluded,
since their repair equals the draft.

\begin{figure}[H]
  \centering
  \includegraphics[width=0.70\linewidth]{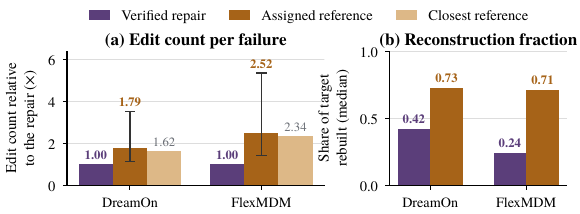}
  \vspace{-5pt}
  \caption{\textbf{Reference answers require larger edits than verified
  repairs.} Exact token LCS, paired by failure, passing rollouts excluded.
  (a) Median edit cost $C$ relative to the verified repair; error bars span
  the 25th to 75th percentiles. \emph{Assigned reference} is the solution the
  Reference Edit arm trained on; \emph{closest reference} is the cheapest of
  the problem's three solutions. (b) Median share of the target that must be
  reconstructed.}
  \label{fig:target-size}
\end{figure}

A reference answer needs a larger edit than the verified repair on 81.8\% of
6,393 paired failures on DreamOn and 88.3\% of 6,132 on FlexMDM
(Figure~\ref{fig:target-size}a). The median ratio is 1.79 on DreamOn and 2.52
on FlexMDM. The result does not depend on which reference the arm trained on:
using the closest of each problem's three reference solutions lowers the median
only to 1.62 and 2.34. In the unit the objective trains on, a repair asks the
model to rebuild 0.42 (DreamOn) and 0.24 (FlexMDM) of the target, compared with
0.73 and 0.71 for a reference (Figure~\ref{fig:target-size}b).

The spread matters as much as the median. The lower quartile of the ratio is
1.14 on DreamOn and 1.43 on FlexMDM, so on about a quarter of failures the two
targets require nearly the same edit. The size of the ratio also depends on the
alignment: an AST-based alignment finds more shared structure and gives larger
ratios, while the ordering is the same under both.

\subsection{Repaired and Unrepaired Failures}
\label{app:repaired}

The teacher repairs only part of the student's failures: 6,432 of 18,374
on FlexMDM and 6,600 of 16,279 on DreamOn. VEDI trains on the repaired ones.
We therefore check how the repaired failures differ from the rest, and whether
the gains of VEDI are limited to the kind of problem that the teacher can
repair.

\begin{figure}[H]
  \centering
  \includegraphics[width=\linewidth]{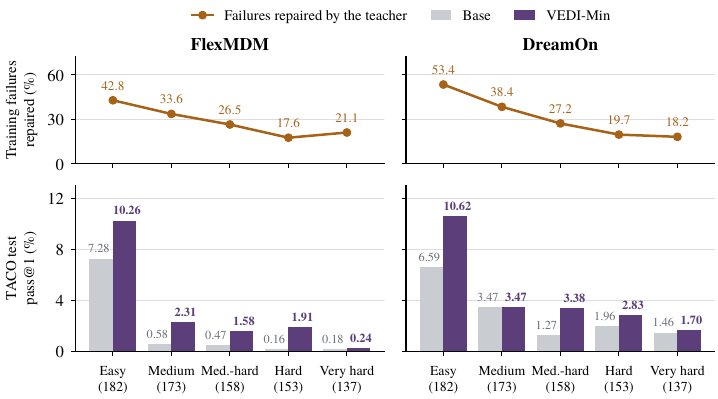}
  \vspace{-4pt}
  \caption{\textbf{Repair coverage and TACO pass@1 by difficulty.} Top:
  share of the student's training failures for which the teacher produced a
  verified repair (\%). Bottom: pass@1 (\%) on the TACO test problems of each
  difficulty, with the number of test problems in parentheses; VEDI-Min is the
  arm of Table~\ref{tab:main_results}. Coverage falls with difficulty, while
  the gains extend up to hard problems.}
  \label{fig:difficulty}
\end{figure}

\paragraph{Difficulty.} The teacher repairs failures on easy problems
more often: coverage falls from 42.8\% (FlexMDM) and 53.4\% (DreamOn) on easy
problems to about 20\% on the two hardest levels
(Figure~\ref{fig:difficulty}).

\paragraph{Generalization.} The gain of VEDI is not confined to easy
problems. On FlexMDM, pass@1 rises at every level up to hard, and on DreamOn
at every level except medium, where it is unchanged
(Figure~\ref{fig:difficulty}). On very hard problems both backbones
change little (0.18 to 0.24 and 1.46 to 1.70), so the supervision does not
reach the hardest problems.

\begin{table}[H]
  \centering
  \caption{\textbf{Repaired versus unrepaired failures.} All statistics are
  measured on the student's failed programs. Error types are shares of
  failures (\%); \emph{tests passed} is the mean share of tests that the
  failed program passes (\%).}
  \label{tab:repaired_stats}
  \vspace{6pt}
  \small
  \setlength{\tabcolsep}{5pt}
  \begin{tabular}{@{}lrrrr@{}}
    \toprule
    & \multicolumn{2}{c}{FlexMDM} & \multicolumn{2}{c}{DreamOn} \\
    \cmidrule(lr){2-3}\cmidrule(l){4-5}
    & Repaired & Unrepaired & Repaired & Unrepaired \\
    \midrule
    Failures & 6,432 & 11,942 & 6,600 & 9,679 \\
    Wrong answer & 61.4 & 57.4 & 65.7 & 62.0 \\
    Syntax error & 18.7 & 20.9 & 10.9 & 14.2 \\
    Runtime error & 12.2 & 12.7 & 20.6 & 21.1 \\
    Tests passed & 10.3 & 6.5 & 11.4 & 8.1 \\
    \bottomrule
  \end{tabular}
\end{table}

\paragraph{Error type and test results.} Within these limits the repaired
failures are not a special kind of failure. Their error types are close to
those of the unrepaired failures (Table~\ref{tab:repaired_stats}). The repaired failures are also not almost-correct programs. Most of them pass
no test at all (75.8\% on FlexMDM and 72.3\% on DreamOn), and most come from
problems that the student did not solve in any rollout (87.4\% and 80.7\%).
On average they pass only slightly more tests than the unrepaired failures.

%% file: sec/f_qualitative_examples.tex
\section{Qualitative Examples}
\label{app:qualitative_examples}

\paragraph{Training transitions.}
Figure~\ref{fig:qual-train} shows student failures from the TACO training split with their verified
teacher repair and the dataset reference that Reference Edit aligns to instead. For each backbone, one
case is a one-token slip and one is a logic fix. On DreamOn, the first draft writes \texttt{in(n)} for
\texttt{in range(n)}; the repair adds \texttt{range}, whereas the reference rebuilds the program around
a set. The second draft halves both nodes on every step, so they never meet at different depths; the
repair adds the missing \texttt{if a > b} branch at one site, whereas the reference reimplements the
loop with parity cases. On FlexMDM, the first draft tests \texttt{\_\_main\_\_} instead of
\texttt{\_\_name\_\_}, so \texttt{main()} never runs; the repair changes one identifier in a 24-line
draft. The second draft iterates over rows as if they were columns and never resets
\texttt{started}; the repair fixes both sites, whereas the reference is a different program built on
\texttt{groupby}. Although these cases are selected for legibility rather than
representativeness, they reflect the population-level pattern in
Appendix~\ref{app:target-size}: the repair keeps the draft's structure,
whereas the reference rewrites most of it.

\paragraph{Generations after training.}
Figure~\ref{fig:qual-gen} shows HumanEval programs that \textsc{Base}, \textsc{Repair SFT + Draft}, and
\textsc{VEDI-Min} generate from the prompt alone. For each backbone we show one problem that both trained
models solve and one that only \textsc{VEDI-Min} solves, chosen for a \textsc{VEDI-Min} answer that stays
close to the \textsc{Base} program. In the first case, \textsc{Base} checks whether the array is already sorted
and ignores rotation; \textsc{VEDI-Min} keeps its guard and loop and replaces only the test inside the
loop, whereas \textsc{Repair SFT + Draft} writes a new body around a rotated slice. In the second,
\textsc{Base} seeds the running maximum with \texttt{numbers[0]}, which fails on an empty list;
\textsc{VEDI-Min} changes that one initializer to \texttt{float('-inf')}, whereas \textsc{Repair SFT +
Draft} reproduces the \textsc{Base} program token for token, bug included.

On FlexMDM (seed 10234, 8 samples), samples are picked by a fixed rule: a failing \textsc{Base} sample,
then the passing \textsc{VEDI-Min} sample closest to it, then the \textsc{Repair SFT + Draft} sample
closest to it. In the first case, the \textsc{Base} sample reverses the no-letter string twice and appends
lowercase letters in both branches; \textsc{VEDI-Min} keeps its structure and fixes both lines, whereas
the passing \textsc{Repair SFT + Draft} sample is a different program built on a
\texttt{for}\ldots\texttt{else}. Over 8 samples, however, \textsc{Repair SFT + Draft} passes 3, the
same as \textsc{Base}, and \textsc{VEDI-Min} passes 8. In the second, the \textsc{Base} sample stops
counting digits after the first one; \textsc{VEDI-Min} keeps the checks in order and replaces the
counting loop with a \texttt{sum}, whereas \textsc{Repair SFT + Draft} reorders the checks and adds
\texttt{name.isalpha()}, which wrongly rejects names containing digits. \textsc{VEDI-Min} and
\textsc{Base} both pass 5 of 8 samples and \textsc{Repair SFT + Draft} passes none, so this gain is over
\textsc{Repair SFT + Draft} only.

\begin{figure}[p]
  \centering
  \quallegend{\qualswatch{QualBug}{draft lines the repair changes}\hspace{10pt}\qualswatch{QualAdd}{the repair's version}\hspace{10pt}\qualswatch{QualRef}{reference lines that differ from the draft}}
  \qualbackbone{DreamOn}
  \qualcase{Report whether each name has been seen before}{TACO 002565}{runtime error, 0 of 12 tests passed}
  \begin{minipage}[t]{0.325\linewidth}
    \qualhead{Student failure}{\qualfail\ fails $\cdot$ 67 tokens}
    \begin{Verbatim}[fontsize=\qualfont, breaklines, breakanywhere, breaksymbolleft={}, frame=single, framesep=2pt, rulecolor=\color{black!25}, framerule=0.3pt, highlightlines={2}, highlightcolor=QualBug]
n = int(input())
s = [input() for _ in(n)]
ans = []
d = {}
for i in range(n):
    if s[i] in d:
        ans.append("YES")
    else:
        ans.append("NO")
        d[s[i]] = 1
print("\n".join(ans))
    \end{Verbatim}
  \end{minipage}\hfill
  \begin{minipage}[t]{0.325\linewidth}
    \qualhead{Verified repair}{\qualpass\ passes $\cdot$ 2 tokens edited}
    \begin{Verbatim}[fontsize=\qualfont, breaklines, breakanywhere, breaksymbolleft={}, frame=single, framesep=2pt, rulecolor=\color{black!25}, framerule=0.3pt, highlightlines={2}, highlightcolor=QualAdd]
n = int(input())
s = [input() for _ in range(n)]
ans = []
d = {}
for i in range(n):
    if s[i] in d:
        ans.append("YES")
    else:
        ans.append("NO")
        d[s[i]] = 1
print("\n".join(ans))
    \end{Verbatim}
  \end{minipage}\hfill
  \begin{minipage}[t]{0.325\linewidth}
    \qualhead{Reference}{\qualpass\ passes $\cdot$ 65 edited}
    \begin{Verbatim}[fontsize=\qualfont, breaklines, breakanywhere, breaksymbolleft={}, frame=single, framesep=2pt, rulecolor=\color{black!25}, framerule=0.3pt, highlightlines={1,2,3,4,5,6,7,8}, highlightcolor=QualRef]
def main():
    N = int(input())
    memo = set()
    for _ in range(N):
        s = input()
        print('YES' if s in memo else 'NO')
        memo.add(s)
main()
    \end{Verbatim}
  \end{minipage}
  \par\vspace{2pt}
  \qualcase{Lowest common ancestor in an implicit binary tree}{TACO 002356}{wrong answer, 0 of 1 tests passed}
  \begin{minipage}[t]{0.325\linewidth}
    \qualhead{Student failure}{\qualfail\ fails $\cdot$ 50 tokens}
    \begin{Verbatim}[fontsize=\qualfont, breaklines, breakanywhere, breaksymbolleft={}, frame=single, framesep=2pt, rulecolor=\color{black!25}, framerule=0.3pt, highlightlines={5,6}, highlightcolor=QualBug]
t = int(input())
for _ in range(t):
    a, b = map(int, input().split())
    while a != b:
        a = a // 2
        b = b // 2
    print(a)
    \end{Verbatim}
  \end{minipage}\hfill
  \begin{minipage}[t]{0.325\linewidth}
    \qualhead{Verified repair}{\qualpass\ passes $\cdot$ 10 tokens edited}
    \begin{Verbatim}[fontsize=\qualfont, breaklines, breakanywhere, breaksymbolleft={}, frame=single, framesep=2pt, rulecolor=\color{black!25}, framerule=0.3pt, highlightlines={5,6,7,8}, highlightcolor=QualAdd]
t = int(input())
for _ in range(t):
    a, b = map(int, input().split())
    while a != b:
        if a > b:
            a = a // 2
        else:
            b = b // 2
    print(a)
    \end{Verbatim}
  \end{minipage}\hfill
  \begin{minipage}[t]{0.325\linewidth}
    \qualhead{Reference}{\qualpass\ passes $\cdot$ 114 edited}
    \begin{Verbatim}[fontsize=\qualfont, breaklines, breakanywhere, breaksymbolleft={}, frame=single, framesep=2pt, rulecolor=\color{black!25}, framerule=0.3pt, highlightlines={1,2,3,4,5,6,7,8,9,10,11,12,13,14,15,16,17}, highlightcolor=QualRef]
test = int(input())
for i in range(test):
    a , b = [int(x) for x in input().split()]
    p1 = a
    p2 = b
    while p1 != p2:
        if p1 > p2:
            if p1 % 2 == 0:
                p1 /= 2
            else:
                p1 = ( p1  - 1) / 2
        elif p2 > p1:
            if p2 % 2 == 0:
                p2 /= 2
            else:
                p2 = ( p2  - 1) / 2
    print(p1)
    \end{Verbatim}
  \end{minipage}
  \par\vspace{5pt}\qualbackbone{FlexMDM}
  \qualcase{Count distinct x and y coordinates}{TACO 000810}{runtime error, 0 of 1 tests passed}
  \begin{minipage}[t]{0.325\linewidth}
    \qualhead{Student failure}{\qualfail\ fails $\cdot$ 133 tokens}
    \begin{Verbatim}[fontsize=\qualfont, breaklines, breakanywhere, breaksymbolleft={}, frame=single, framesep=2pt, rulecolor=\color{black!25}, framerule=0.3pt, highlightlines={21}, highlightcolor=QualBug]
import sys
def main():
    input = sys.stdin.read().split()
    idx = 0
    T = int(input[idx])
    idx += 1
    for _ in range(T):
        N = int(input[idx])
        idx += 1
        xs = set()
        ys = set()
        for _ in range(N):
            x = int(input[idx])
            idx += 1
            y = int(input[idx])
            idx += 1
            xs.add(x)
            ys.add(y)
        total = len(xs) + len(ys)
        print(total)
if __main__ == "__main__":
    main()
    \end{Verbatim}
  \end{minipage}\hfill
  \begin{minipage}[t]{0.325\linewidth}
    \qualhead{Verified repair}{\qualpass\ passes $\cdot$ 2 tokens edited}
    \begin{Verbatim}[fontsize=\qualfont, breaklines, breakanywhere, breaksymbolleft={}, frame=single, framesep=2pt, rulecolor=\color{black!25}, framerule=0.3pt, highlightlines={21}, highlightcolor=QualAdd]
import sys
def main():
    input = sys.stdin.read().split()
    idx = 0
    T = int(input[idx])
    idx += 1
    for _ in range(T):
        N = int(input[idx])
        idx += 1
        xs = set()
        ys = set()
        for _ in range(N):
            x = int(input[idx])
            idx += 1
            y = int(input[idx])
            idx += 1
            xs.add(x)
            ys.add(y)
        total = len(xs) + len(ys)
        print(total)
if __name__ == "__main__":
    main()
    \end{Verbatim}
  \end{minipage}\hfill
  \begin{minipage}[t]{0.325\linewidth}
    \qualhead{Reference}{\qualpass\ passes $\cdot$ 118 edited}
    \begin{Verbatim}[fontsize=\qualfont, breaklines, breakanywhere, breaksymbolleft={}, frame=single, framesep=2pt, rulecolor=\color{black!25}, framerule=0.3pt, highlightlines={1,2,3,4,5,6,7,8,9,10}, highlightcolor=QualRef]
n = int(input())
for i in range(n):
    k = int(input())
    l1 = []
    l2 = []
    for i in range(k):
        (a, b) = map(int, input().split())
        l1.append(a)
        l2.append(b)
    print(len(set(l1)) + len(set(l2)))
    \end{Verbatim}
  \end{minipage}
  \par\vspace{2pt}
  \qualcase{Count the disconnected segments of a wall}{TACO 000961}{wrong answer, 0 of 12 tests passed}
  \begin{minipage}[t]{0.325\linewidth}
    \qualhead{Student failure}{\qualfail\ fails $\cdot$ 65 tokens}
    \begin{Verbatim}[fontsize=\qualfont, breaklines, breakanywhere, breaksymbolleft={}, frame=single, framesep=2pt, rulecolor=\color{black!25}, framerule=0.3pt, highlightlines={5}, highlightcolor=QualBug]
R, C = map(int, input().split())
columns = [input().strip() for _ in range(R)]
count = 0
started = False
for col in columns:
    if 'B' in col:
        if not started:
            count += 1
            started = True
print(count)
    \end{Verbatim}
  \end{minipage}\hfill
  \begin{minipage}[t]{0.325\linewidth}
    \qualhead{Verified repair}{\qualpass\ passes $\cdot$ 13 tokens edited}
    \begin{Verbatim}[fontsize=\qualfont, breaklines, breakanywhere, breaksymbolleft={}, frame=single, framesep=2pt, rulecolor=\color{black!25}, framerule=0.3pt, highlightlines={5,10,11}, highlightcolor=QualAdd]
R, C = map(int, input().split())
columns = [input().strip() for _ in range(R)]
count = 0
started = False
for col in zip(*columns):
    if 'B' in col:
        if not started:
            count += 1
            started = True
    else:
        started = False
print(count)
    \end{Verbatim}
  \end{minipage}\hfill
  \begin{minipage}[t]{0.325\linewidth}
    \qualhead{Reference}{\qualpass\ passes $\cdot$ 126 edited}
    \begin{Verbatim}[fontsize=\qualfont, breaklines, breakanywhere, breaksymbolleft={}, frame=single, framesep=2pt, rulecolor=\color{black!25}, framerule=0.3pt, highlightlines={1,2,3,4,5,6,7,8,9,10,11,12,13,14,15,16,17}, highlightcolor=QualRef]
mod = 1000000007
ii = lambda : int(input())
si = lambda : input()
dgl = lambda : list(map(int, input()))
f = lambda : map(int, input().split())
il = lambda : list(map(int, input().split()))
ls = lambda : list(input())
from itertools import groupby
(n, m) = f()
cnt = 0
x = ''
for i in range(n):
    x = si()
c = 0
for (i, j) in groupby(x):
    c += i == 'B'
print(c)
    \end{Verbatim}
  \end{minipage}
  \caption{\textbf{Training transitions: one student failure, two candidate targets.}
  Red marks the draft lines the teacher changed, green the teacher's version of them, and gray the dataset
  reference. Edit counts are exact token-LCS costs (changed draft tokens plus inserted tokens).}
  \label{fig:qual-train}
\end{figure}

\begin{figure}[p]
  \centering
  \quallegend{\qualswatch{QualBug}{Base lines replaced by VEDI-Min}\hspace{10pt}\qualswatch{QualAdd}{changed by VEDI-Min}\hspace{10pt}\qualswatch{QualAlt}{differs from Base in Repair SFT + Draft}}
  \qualbackbone{DreamOn}
  \qualcase{Can one rotation sort the array?}{HumanEval/109}{both trained samples pass}
  \begin{minipage}[t]{0.325\linewidth}
    \qualhead{Base}{\qualfail\ 0/4 pass}
    \begin{Verbatim}[fontsize=\qualfont, breaklines, breakanywhere, breaksymbolleft={}, frame=single, framesep=2pt, rulecolor=\color{black!25}, framerule=0.3pt, highlightlines={4,5,6,7}, highlightcolor=QualBug]
def move_one_ball(arr):
    if not arr:
        return True
    for i in range(1, len(arr)):
        if arr[i] < arr[i - 1]:
            return False
    return True
    \end{Verbatim}
  \end{minipage}\hfill
  \begin{minipage}[t]{0.325\linewidth}
    \qualhead{Repair SFT + Draft}{\qualpass\ 4/4 pass $\cdot$ sim.\ 0.40}
    \begin{Verbatim}[fontsize=\qualfont, breaklines, breakanywhere, breaksymbolleft={}, frame=single, framesep=2pt, rulecolor=\color{black!25}, framerule=0.3pt, highlightlines={4,5,6,7,8,9}, highlightcolor=QualAlt]
    def move_one_ball(arr):
        if not arr:
            return True
        n = len(arr)
        for i in range(n):
            rotated = arr[-i:] + arr[:-i]
            if all((x <= y for (x, y) in zip(rotated, rotated[1:]))):
                return True
        return False
    \end{Verbatim}
  \end{minipage}\hfill
  \begin{minipage}[t]{0.325\linewidth}
    \qualhead{VEDI-Min}{\qualpass\ 4/4 pass $\cdot$ sim.\ 0.80}
    \begin{Verbatim}[fontsize=\qualfont, breaklines, breakanywhere, breaksymbolleft={}, frame=single, framesep=2pt, rulecolor=\color{black!25}, framerule=0.3pt, highlightlines={4,5,6,7}, highlightcolor=QualAdd]
def move_one_ball(arr):
    if not arr:
        return True
    for i in range(len(arr)):
        if arr[i:] + arr[:i] == sorted(arr):
            return True
    return False
    \end{Verbatim}
  \end{minipage}
  \par\vspace{2pt}
  \qualcase{Rolling maximum}{HumanEval/9}{only the VEDI-Min sample passes}
  \begin{minipage}[t]{0.325\linewidth}
    \qualhead{Base}{\qualfail\ 0/4 pass}
    \begin{Verbatim}[fontsize=\qualfont, breaklines, breakanywhere, breaksymbolleft={}, frame=single, framesep=2pt, rulecolor=\color{black!25}, framerule=0.3pt, highlightlines={3}, highlightcolor=QualBug]
def rolling_max(numbers: List[int]) -> List[int]:
    result = []
    current_max = numbers[0]
    for num in numbers:
        current_max = max(current_max, num)
        result.append(current_max)
    return result
    \end{Verbatim}
  \end{minipage}\hfill
  \begin{minipage}[t]{0.325\linewidth}
    \qualhead{Repair SFT + Draft}{\qualfail\ 0/4 pass $\cdot$ sim.\ 1.00}
    \begin{Verbatim}[fontsize=\qualfont, breaklines, breakanywhere, breaksymbolleft={}, frame=single, framesep=2pt, rulecolor=\color{black!25}, framerule=0.3pt]
def rolling_max(numbers: List[int]) -> List[int]:
    result = []
    current_max = numbers[0]
    for num in numbers:
        current_max = max(current_max, num)
        result.append(current_max)
    return result
    \end{Verbatim}
  \end{minipage}\hfill
  \begin{minipage}[t]{0.325\linewidth}
    \qualhead{VEDI-Min}{\qualpass\ 4/4 pass $\cdot$ sim.\ 0.89}
    \begin{Verbatim}[fontsize=\qualfont, breaklines, breakanywhere, breaksymbolleft={}, frame=single, framesep=2pt, rulecolor=\color{black!25}, framerule=0.3pt, highlightlines={3}, highlightcolor=QualAdd]
def rolling_max(numbers: List[int]) -> List[int]:
    result = []
    current_max = float('-inf')
    for num in numbers:
        current_max = max(current_max, num)
        result.append(current_max)
    return result
    \end{Verbatim}
  \end{minipage}
  \par\vspace{20pt}\qualbackbone{FlexMDM}
  \qualcase{Swap letter case, or reverse a string with no letters}{HumanEval/161}{both trained samples pass}
  \begin{minipage}[t]{0.325\linewidth}
    \qualhead{Base}{\qualfail\ 3/8 pass}
    \begin{Verbatim}[fontsize=\qualfont, breaklines, breakanywhere, breaksymbolleft={}, frame=single, framesep=2pt, rulecolor=\color{black!25}, framerule=0.3pt, highlightlines={3,6,7,8,9,10}, highlightcolor=QualBug]
def solve(s):
    if not any((char.isalpha() for char in s)):
        return s[::-1][::-1]
    result = []
    for char in s:
        if char.islower():
            result.append(char.upper())
            result.append(char.lower())
        elif char.isupper():
            result.append(char.lower())
        else:
            result.append(char)
    return ''.join(result)
    \end{Verbatim}
  \end{minipage}\hfill
  \begin{minipage}[t]{0.325\linewidth}
    \qualhead{Repair SFT + Draft}{\qualpass\ 3/8 pass $\cdot$ sim.\ 0.34}
    \begin{Verbatim}[fontsize=\qualfont, breaklines, breakanywhere, breaksymbolleft={}, frame=single, framesep=2pt, rulecolor=\color{black!25}, framerule=0.3pt, highlightlines={3,4,5,6}, highlightcolor=QualAlt]
def solve(s):
    for char in s:
        if char.isalpha():
            return ''.join((char.upper() if char.islower() else char.lower() for char in s))
    else:
        return s[::-1]
    \end{Verbatim}
  \end{minipage}\hfill
  \begin{minipage}[t]{0.325\linewidth}
    \qualhead{VEDI-Min}{\qualpass\ 8/8 pass $\cdot$ sim.\ 0.85}
    \begin{Verbatim}[fontsize=\qualfont, breaklines, breakanywhere, breaksymbolleft={}, frame=single, framesep=2pt, rulecolor=\color{black!25}, framerule=0.3pt, highlightlines={3,6,7,8,9,10}, highlightcolor=QualAdd]
def solve(s):
    if not any((char.isalpha() for char in s)):
        return s[::-1]
    result = []
    for char in s:
        if char.isalpha():
            if char.islower():
                result.append(char.upper())
            else:
                result.append(char.lower())
        else:
            result.append(char)
    return ''.join(result)
    \end{Verbatim}
  \end{minipage}
  \par\vspace{2pt}
  \qualcase{Validate a file name}{HumanEval/141}{only the VEDI-Min sample passes}
  \begin{minipage}[t]{0.325\linewidth}
    \qualhead{Base}{\qualfail\ 5/8 pass}
    \begin{Verbatim}[fontsize=\qualfont, breaklines, breakanywhere, breaksymbolleft={}, frame=single, framesep=2pt, rulecolor=\color{black!25}, framerule=0.3pt, highlightlines={5,7,8,9,10,11,14}, highlightcolor=QualBug]
def file_name_check(file_name):
    if file_name.count('.') != 1:
        return 'No'
    (name, extension) = file_name.split('.')
    if not name or not name[0].isalpha():
        return 'No'
    digit_count = 0
    for char in name:
        if char.isdigit():
            digit_count += 1
            break
    if digit_count > 3:
        return 'No'
    if extension not in ['txt', 'exe', 'dll']:
        return 'No'
    return 'Yes'
    \end{Verbatim}
  \end{minipage}\hfill
  \begin{minipage}[t]{0.325\linewidth}
    \qualhead{Repair SFT + Draft}{\qualfail\ 0/8 pass $\cdot$ sim.\ 0.69}
    \begin{Verbatim}[fontsize=\qualfont, breaklines, breakanywhere, breaksymbolleft={}, frame=single, framesep=2pt, rulecolor=\color{black!25}, framerule=0.3pt, highlightlines={2,3,7,9,11,12,13}, highlightcolor=QualAlt]
def file_name_check(file_name):
    if sum((char.isdigit() for char in file_name)) > 3:
        return 'No'
    if file_name.count('.') != 1:
        return 'No'
    (name, extension) = file_name.split('.')
    if not name or not extension:
        return 'No'
    if not name.isalpha():
        return 'No'
    if extension in ['txt', 'exe', 'dll']:
        return 'Yes'
    return 'No'
    \end{Verbatim}
  \end{minipage}\hfill
  \begin{minipage}[t]{0.325\linewidth}
    \qualhead{VEDI-Min}{\qualpass\ 5/8 pass $\cdot$ sim.\ 0.89}
    \begin{Verbatim}[fontsize=\qualfont, breaklines, breakanywhere, breaksymbolleft={}, frame=single, framesep=2pt, rulecolor=\color{black!25}, framerule=0.3pt, highlightlines={5,7,8,9,12}, highlightcolor=QualAdd]
def file_name_check(file_name):
    if file_name.count('.') != 1:
        return 'No'
    (name, extension) = file_name.split('.')
    if not name:
        return 'No'
    if not name[0].isalpha():
        return 'No'
    digit_count = sum((1 for char in name if char.isdigit()))
    if digit_count > 3:
        return 'No'
    if extension not in ['txt', 'exe', 'exe', 'dll']:
        return 'No'
    return 'Yes'
    \end{Verbatim}
  \end{minipage}
  \caption{\textbf{HumanEval generations after training}, at the checkpoints of
  Table~\ref{tab:main_results}. Green marks what VEDI-Min changed relative to Base, red the Base lines it
  replaced, and amber what Repair SFT + Draft wrote differently from Base. Headers give whether the sample shown passes, the pass count over
  all samples, and the similarity of the sample to the Base sample shown (\emph{sim.}, token-level matching ratio;
  1 means identical).}
  \label{fig:qual-gen}
\end{figure}

%% file: sec/e_prompts.tex
\clearpage
\section{Prompt Templates}
\label{app:prompt_templates}

The following templates are taken from the code used for data collection and
training. Braced fields are filled per example, and bracketed blocks are
included only when the corresponding evidence is available. The repair
teacher sees execution feedback; no execution feedback enters a student
training input.

\subsection{Repair-Teacher Prompts}

\begin{promptbox}{System message}
You are an expert Python engineer. You will be shown
a problem statement, a candidate solution,
and evidence of how it fails.

Your goal, in priority order:
1. Produce a COMPLETE program that correctly solves the stated problem.
   This comes first. A short or partial answer is a failure
   even if it is close to the candidate.
2. Keep the parts of the candidate that are correct and useful.
3. Among programs that are fully correct,
   prefer the one that changes less.

If the candidate is incomplete, truncated, or structurally unusable,
replace large spans or rewrite it entirely -- that is expected
and correct.
Do not preserve a broken structure, a broken approach, or misleading
variable names just because the candidate had them.

Read the whole problem statement and handle the input and
output format it specifies, including printing the result.

Do not add comments explaining the fix. Reply with the complete
program in a single ```python code block, and nothing else.
\end{promptbox}

\begin{promptbox}{User message}
# Problem
{problem_statement}

# Candidate solution
```python
{student_draft}
```

# Failure evidence
Result: {outcome}. Passed {n_tests_passed} of {n_tests_total} tests.
[The entry point must remain a function named `{fn_name}`
 that returns its answer; do not read stdin.]

[Traceback:
```
{traceback}
```]

[Failing case {index}:
  input:
{stdin}
  expected output:
{expected}
  actual output:
{actual}]

# Task
Return the complete corrected program in one ```python block. Make the
smallest change that fixes the failure.
\end{promptbox}

The problem statement is middle-truncated at 6,000 characters, each failing
case field at 1,500 characters, and the traceback at 1,200 characters. The
template supports up to three distinct failing cases.

\subsection{Draft-Conditioning Prompt}

The canonical student prompt ends in an open \texttt{`}\texttt{`}\texttt{`}\texttt{python} fence. That
fence is removed and the following block is appended. Unlike the repair
teacher prompt, this training prompt contains no execution feedback.

\begin{promptbox}{Draft-conditioning prompt}
{canonical_student_prompt_without_trailing_fence}

# Candidate solution
```python
{student_draft}
```

# Task
Revise the candidate solution into a complete correct program
that solves the problem above. If the candidate is already correct,
reproduce it.
Write only the program.

```python
\end{promptbox}